\documentclass[letterpaper]{article} 
\usepackage{aaai2027}
\usepackage[hyphens]{url}  
\usepackage{graphicx} 
\usepackage{natbib}  
\usepackage{caption} 
\usepackage{algorithm}
\usepackage{algorithmic}

\usepackage{newfloat}
\usepackage{listings}
\DeclareCaptionStyle{ruled}{labelfont=normalfont,labelsep=colon,strut=off} 
\floatstyle{ruled}
\newfloat{listing}{tb}{lst}{}
\floatname{listing}{Listing}

\usepackage{booktabs}
\usepackage{amsmath}
\usepackage{amssymb}
\newtheorem{theorem}{Theorem}
\newtheorem{lemma}[theorem]{Lemma}
\newtheorem{corollary}{Corollary}

\usepackage{array}
\usepackage{tikz}
\usetikzlibrary{graphs,graphs.standard,arrows}

\newdimen\arrowsize
\pgfarrowsdeclare{arcsq}{arcsq}
{
	\arrowsize=1pt
	\advance\arrowsize by .5\pgflinewidth
	\pgfarrowsleftextend{-0\arrowsize-.0\pgflinewidth}
	\pgfarrowsrightextend{.0\pgflinewidth}
}
{
	\arrowsize=.8pt
	\advance\arrowsize by .5\pgflinewidth
	\pgfsetdash{}{0pt} 
	\pgfsetroundjoin   
	\pgfsetroundcap    
    \pgfsetlinewidth{0.8pt} 
	\pgfpathmoveto{\pgfpoint{0\arrowsize}{0\arrowsize}}
	\pgfpatharc{-90}{-130}{5\arrowsize}
	\pgfusepathqstroke
	\pgfpathmoveto{\pgfpointorigin}
	\pgfpatharc{90}{130}{5\arrowsize}
	\pgfusepathqstroke
}

\newtheorem{definition}{Definition}
\newtheorem{assumption}{Assumption}
\newtheorem{remark}{Remark}

\title{Beyond Multiple Proxies: Bivariate Latent Causal Discovery from Mixed Data} %
\author {
    Yan Zeng\textsuperscript{\rm 1},
    Zhiqiang Lai\textsuperscript{\rm 1},
    Keli Zhou\textsuperscript{\rm 1},
    Furan Liu\textsuperscript{\rm 1},
    Feng Xie\textsuperscript{\rm 1}\corresponding
}
\affiliations {
    \textsuperscript{\rm 1}School of Mathematics and Statistics, \\Beijing Technology and Business University, \\Beijing, China\\
    yanazeng013@btbu.edu.cn,
    2531051079@st.btbu.edu.cn,
    2531051095@st.btbu.edu.cn,\\
    2631051008@st.btbu.edu.cn,
    fengxie@btbu.edu.cn
}

\begin{document}

\maketitle

\begin{abstract}
Identifying the causal direction between continuous latent variables from purely observational data is a fundamental challenge, particularly in the regime of bivariate mixed data where conventional multi-proxy identifiability conditions collapse. In this paper, we theoretically establish that under non-injective causal mechanisms, the directional asymmetry of the latent generative process leaves a persistent, identifiable footprint in the observed joint distribution, despite the information loss caused by ordinal discrete mappings. In particular, we first propose a bivariate CAusal Latent Mixed Model (CALM). Grounded in the principles of directional dependence, we then develop a novel, nonparametric causal discovery framework. With the derived observable rank representations alongside interval-based error corrections, our CALM approach robustly quantifies and bounds the directional asymmetry without relying on intractable latent density estimation. Extensive experiments on synthetic datasets and real-world benchmarks demonstrate that our method recovers underlying latent causal structures with high accuracy, significantly outperforming SOTA baselines.
\end{abstract}

\begin{links}
    \link{Code}{https://github.com/zhiqiang-lai/CALM}
\end{links}


\section{Introduction}

Discovering causal structures from observational data is a fundamental pillar of artificial intelligence, serving as the cognitive foundation for robust decision-making and explainable machine learning~\cite{Pearl2000causality,spirtes2000causation,scholkopf2021toward}. While conventional causal discovery frameworks have achieved remarkable success, they predominantly rely on the stringent assumption of causal sufficiency. In real-world applications, ranging from clinical diagnostics to socio-economic modeling, the variables we observe are rarely the underlying causal drivers themselves; instead, they are manifest proxies generated by unobserved, continuous latent variables~\cite{bollen1989structural}. Thus, Latent Variable Causal Discovery (LVCD) has emerged as a critical frontier in causality.

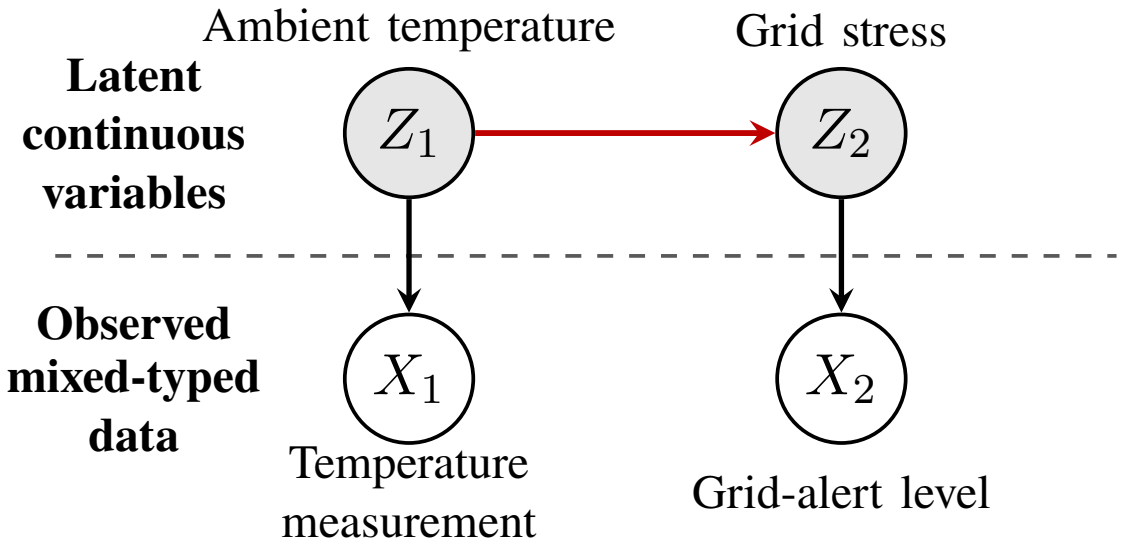
\begin{figure}[t]
	\centering
    \begin{tikzpicture}[
    scale=0.65,
    line width=0.7pt,
    inner sep=0.5mm
    ]

    \draw (-2.2, 1.5) node(Z1)
    [
    circle,
    minimum size=0.85cm,
    draw,
    fill=gray!20
    ]
    {{\large $Z_1$}};

    \draw (2.2, 1.5) node(Z2)
    [
    circle,
    minimum size=0.85cm,
    draw,
    fill=gray!20
    ]
    {{\large $Z_2$}};

    \draw (-2.2, -1.0) node(X1)
    [
    circle,
    minimum size=0.85cm,
    draw,
    fill=white
    ]
    {{\large $X_1$}};

    \draw (2.2, -1.0) node(X2)
    [
    circle,
    minimum size=0.85cm,
    draw,
    fill=white
    ]
    {{\large $X_2$}};

    \draw (-2.2, 2.55) node
    [
    align=center,
    text width=3.5cm
    ]
    {{\small
    Ambient temperature
    }};

    \draw (2.2, 2.55) node
    [
    align=center,
    text width=3.2cm
    ]
    {{\small
    Grid stress
    }};

    \draw (-2.2, -2.15) node
    [
    align=center,
    text width=3.1cm
    ]
    {{\small
    Temperature
    measurement
    }};

    \draw (2.2, -2.15) node
    [
    align=center,
    text width=3.1cm
    ]
    {{\small
    Grid-alert
    level
    }};

    \draw (-5.0, 1.5) node
    [
    align=center,
    text width=2.8cm
    ]
    {{\small\bfseries
    Latent\\
    continuous variables
    }};

    \draw (-5.0, -1.0) node
    [
    align=center,
    text width=3.0cm
    ]
    {{\small\bfseries
    Observed\\
    mixed-typed \\data
    }};
    \draw[
    dashed,
    color=black!65,
    line width=0.7pt
    ]
    (-5.8, 0.25) -- (5.0, 0.25);
    \draw[
    ->,
    color=red!75!black,
    line width=1.1pt,
    >=stealth
    ]
    (Z1) -- (Z2);
    \draw[
    ->,
    color=black,
    line width=1pt,
    >=stealth
    ]
    (Z1) -- (X1);
    \draw[
    ->,
    color=black,
    line width=1pt,
    >=stealth
    ]
    (Z2) -- (X2);

        \end{tikzpicture}
		\caption{A graphical example of our model, where ambient temperature
        $Z_1$ causes grid stress $Z_2$, observed as a continuous measurement $X_1$
        and ordinal alert level $X_2$, respectively.}
    \label{fig:motivating_example}
\end{figure}

In recent years, significant theoretical progress has been made in LVCD. Existing literature can be broadly categorized by their mathematical mechanisms: classical measurement models leverage vanishing tetrads to identify pure latent clusters~\cite{silva2006learning}; higher-order statistical methods exploit Triad constraints~\cite{cai2019triad} or Generalized Independent Noise (GIN) conditions~\cite{xie2020generalized,XieGIN2024} to infer causal directions among latent variables; more recently, algebraic frameworks utilize covariance matrix rank conditions~\cite{dong2024versatile} or higher-order tensor rank decompositions~\cite{chen2025identification} to accommodate versatile or nonlinear latent structures. However, these LVCD frameworks suffer from two major limitations when deployed in complex real-world environments. \textit{First}, they rely heavily on multiple proxies, typically requiring at least three or four observed variables per latent factor to achieve identifiability. When reduced to the extreme bivariate case, where two latent variables generate exactly two observed proxies, these identified conditions collapse, rendering LVCD methods inapplicable. \textit{Second}, existing LVCD models almost universally assume homogeneous, continuous data. Real-world observations are often mixed and coarsened. As illustrated in
Figure~\ref{fig:motivating_example}, ambient temperature affects grid stress through heating and cooling
demand, often with a U-shaped relationship \cite{zhang2022extreme}, while the former
is continuously measured and the latter is recorded as ordinal alerts. When
continuous latent spaces undergo discrete mappings, conventional estimators
relying on smooth probability densities or linear algebraic structures become
severely biased or ill-defined, leaving the mixed-modality latent causal
discovery problem fundamentally unresolved.

To relax the multiple-proxy condition, one line of research explores cases where a single latent factor corresponds to exactly one observed variable, formulated as Measurement Error Models (MEM). Existing works~\cite{zhang2018causal} have proven that such bivariate causal directions can be uniquely identified under additive noise and non-Gaussianity. On another front, to handle heterogeneous data types, various methods have been proposed for mixed data causal discovery, leveraging score-based Bayesian network extensions~\cite{andrews2018scoring}, latent Gaussian copula transformations~\cite{cui2016copula,cui2019learning}, and density ratio estimation frameworks~\cite{maeda2025density}. However, these methods in both lines impose stringent assumptions that fail in our target regime. 
Specifically, 1-to-1 MEM strictly requires continuous differentiability and additive noise assumptions, which are violated by categorical discretization. Conversely, existing mixed-data causal discovery methods either assume causal sufficiency or rely on Gaussian copula distributions.

In this paper, we bridge this theoretical gap by addressing the challenging task of identifying the causal direction between two continuous latent variables, $Z_1 \rightarrow Z_2$, given only a bivariate observed pair $(X_1, X_2)$, where $X_1$ and $X_2$ could be mixed, i.e., one is continuous and the other discrete. With the principles of directional dependence within the Probability Integral Transform (PIT) space, we theoretically demonstrate that under a non-injective causal mechanism, the directional asymmetry of the latent generative process is not entirely obliterated by ordinal discrete mappings; instead, it leaves a persistent asymmetric footprint in the joint distribution of the observed data. To operationalize this without relying on intractable latent density estimation, we introduce an efficient framework, comprising observable rank representations and interval-based error corrections, that robustly quantifies and bounds this directional asymmetry across mixed modalities, successfully recovering the latent causal structure purely from observational data. 

The main contributions are summarized as follows:
\begin{itemize}
    \item We take an important step toward latent causal discovery in bivariate mixed-data settings, providing theoretical identifiability guarantees where conventional multi-proxy conditions collapse. 
    \item We establish the link between latent causal asymmetry and observed directional dependence. By decomposing the latent dependence into observable components and unobserved errors, we propose an estimation algorithm that robustly quantifies directional asymmetry without requiring multiple proxies.
    \item Extensive experiments on synthetic datasets with varied discretization schemes and real-world benchmarks demonstrate that our proposed approach identifies underlying latent causal directions with high accuracy, significantly outperforming SOTA methods.
\end{itemize}

\section{Problem Formalization}
Let $\mathcal{D} = \{(x_{1,i}, x_{2,i})\}_{i=1}^{n}$ be an observational dataset consisting of $n$ independent and identically distributed (i.i.d.) samples drawn from a joint distribution over an observed variable pair $(X_1, X_2)$. We focus on the realistic observational regime where the observed variables are manifest proxies generated by two unobserved continuous latent variables, $Z_1, Z_2 \in \mathbb{R}$. To characterize the underlying causal process, we assume without loss of generality that the true latent causal direction is $Z_1 \to Z_2$. The data-generating process is governed by the following mechanisms:
\begin{equation}
    Z_1=\varepsilon_1,
    \qquad
    Z_2=f(Z_1)+\varepsilon_2, 
    \label{eq:latent_anm}
\end{equation}
where $f: \mathbb{R} \to \mathbb{R}$ is an unknown structural causal function, and $\varepsilon_1, \varepsilon_2$ are exogenous random noise variables. The observed proxies $(X_1, X_2)$ are generated from the latent variables $(Z_1, Z_2)$ via channel-specific measurement mappings:
\begin{equation}
    X_1 = g_1(Z_1), \qquad X_2 = g_2(Z_2), 
    \label{eq:measurement_model}
\end{equation}
where $g_1, g_2: \mathbb{R} \to \mathbb{R}$ represent unknown channel-specific measurement mappings. Without loss of generality, we configure one mapping as a strictly monotonic, injective continuous transformation, while the other acts as an ordinal threshold discretization operator. For illustrative clarity throughout this section, we let $g_1$ be strictly monotonic and injective, and let $g_2$ discretize $Z_2$ into an ordered categorical variable taking values in $\{0, 1, \ldots, k-1\}$ according to $k-1$ unknown strictly increasing thresholds $-\infty = \tau_0 < \tau_1 < \cdots < \tau_{k-1} < \tau_k = +\infty$:
\begin{equation}
    X_2 = \sum_{j=0}^{k-1} j \cdot \mathbb{I}(\tau_j \le Z_2 < \tau_{j+1}), 
    \label{eq:discrete_model}
\end{equation}
where $\mathbb{I}(\cdot)$ denotes the indicator function. 

Our primary \textbf{goal} is to recover the latent causal direction, $Z_1 \to Z_2$ or $Z_2 \to Z_1$, solely from the observed dataset $\mathcal{D}$. To render the latent causal structure identifiable from observational data, we first impose the following core assumptions on the underlying generative process.

\begin{assumption}[Independent Noise] The cause variable $\varepsilon_1$ follows an absolutely continuous distribution with a strictly positive probability density $p_{Z_1}(z) > 0$ over its support. The effect noise $\varepsilon_2$ is a real-valued exogenous random variable that is statistically independent of the cause, i.e., $\varepsilon_1 \perp\!\!\!\perp \varepsilon_2$.
\label{ass:1}
\end{assumption}
We do not restrict $\varepsilon_1$ or $\varepsilon_2$ to be Gaussian, nor do we require specific tail properties, allowing for broad applicability.

\begin{assumption}[Non-Injectivity of the Mechanism] Let the noiseless latent effect be denoted by $W = f(Z_1)$.
We assume there exist two disjoint intervals $J_1, J_2 \subseteq \operatorname{supp}(Z_1)$ and an output interval $\mathcal{B}$ with a nonempty interior such that, for each $j \in \{1,2\}$, the restriction $f\vert{}_{J_j}: J_j \to \mathcal{B}$ is a continuously differentiable bijection with non-zero derivatives, i.e., $f'(z) \neq 0$ for all $z \in J_j$. And the distribution of $W$ is atomless, i.e., $\mathbb{P}(W = w) = 0$ for all $w \in \mathbb{R}$.\label{ass:2}
\end{assumption}

Assumption~\ref{ass:2} formalizes that every $w \in \mathcal{B}$ admits at least two distinct preimages $z_{1,1}(w) \in J_1$ and $z_{1,2}(w) \in J_2$ satisfying $f(z_{1,1}(w)) = f(z_{1,2}(w)) = w$. It captures ubiquitous non-monotonic mechanisms in real-world systems, where a single effect value can originate from multiple distinct cause levels.
With these assumptions, we define our model below.

\begin{definition}[CALM Model]\label{def:model}
A Bivariate CAusal Latent Mixed Model, abbreviated as \text{CALM}, is a two-layer model governing an observed proxy pair $(X_1, X_2)$ induced by an unobserved continuous latent pair$(Z_1, Z_2)$. Specifically, the underlying data--generating process satisfies the structural equations and measurement mappings formulated in Eqs.~\eqref{eq:latent_anm}——\eqref{eq:discrete_model}. Furthermore, the model is subject to Assumptions~\ref{ass:1} and~\ref{ass:2}, and adheres to the standard Causal Markov and Faithfulness conditions~\cite{spirtes2000causation} with respect to the underlying latent causal graph $\mathcal{G}$. 
\end{definition}

\begin{remark}[\textbf{Continuous Setting}]\label{rem:rem1_continuous}
    CALM seamlessly generalizes to continuous settings. As the discretization thresholds $k \to \infty$, or when both $g_1$ and $g_2$ act as strictly monotonic continuous injections, the model transitions smoothly into a 1-to-1 MEM. In the special identity case where $g_1(Z_1) = Z_1$ and $g_2(Z_2) = Z_2$, our model recovers classical Additive Noise Models~\cite{hoyer2009nonlinear}.
\end{remark}

\begin{remark}[\textbf{Multi-Proxy Setting}]\label{rem:rem2_multiPro}
    While LVCD paradigms rely on multi-proxy assumptions, CALM pushes the theoretical boundary to solve the extreme bivariate $1$-to-$1$ regime. When auxiliary proxies are available, our bivariate methodology can be applied pairwise or aggregated across proxy sets to boost sample efficiency and estimation robustness.
\end{remark}

\section{Identification of CALM Model}
In this section, we first introduce Directional Dependence (DD) in the Probability Integral Transform (PIT) space~\cite{sungur2005note}. We then investigate the statistical properties of DD under our CALM model, in Lemmas~\ref{lem:reverse_bound} and~\ref{lem:forward_uncertainty}. 
We prove an asymmetric statistical signature of causal directions in the latent space in Theorem~\ref{thm:latent_identifiability}. Finally, we give observational identifiability guarantees, including continuous regimes in Theorem~\ref{thm:observational_identifiability} and mixed-modality regimes in Corollary~\ref{cor:mixed_asymptotic}. All proofs are provided in Appendix~\ref{app:proofs}

\begin{definition}[Directional Dependence in PIT Space]
\label{def:dd}
Let $Z_1$ and $Z_2$ be continuous random variables with marginal cumulative distribution functions $F_{Z_1}$ and $F_{Z_2}$. Define their probability integral transforms as $U=F_{Z_1}(Z_1)$ and $V=F_{Z_2}(Z_2)$, which follow the standard uniform distribution on $[0,1]$. The forward and reverse directional dependence measures are defined as:
\begin{equation}
    \rho_{Z_1\rightarrow Z_2}^{2} = \frac{\operatorname{Var}\!\left(\mathbb{E}[V\mid U]\right)}{\operatorname{Var}(V)} = 12\operatorname{Var}\!\left(\mathbb{E}[V\mid U]\right),
    \label{eq:dd_forward}
\end{equation}
\begin{equation}
    \rho_{Z_2\rightarrow Z_1}^{2} = \frac{\operatorname{Var}\!\left(\mathbb{E}[U\mid V]\right)}{\operatorname{Var}(U)} = 12\operatorname{Var}\!\left(\mathbb{E}[U\mid V]\right).
    \label{eq:dd_backward}
\end{equation}
\end{definition}

Two fundamental properties motivate our choice of DD. First, its conditional-expectation formulation inherently captures complex nonlinear regression dependencies without requiring any parametric functional assumptions. Second, because $\rho_{Z_1\rightarrow Z_2}^{2}$ and $\rho_{Z_2\rightarrow Z_1}^{2}$ are constructed entirely within the uniform PIT rank space, they are strictly invariant to invertible monotonic transformations.
Under a strictly increasing observation transformation, the empirical rank
of $X_1$ coincides with that of its latent variable $Z_1$. In contrast, the
ordinal variable $X_2$ preserves only the category-level ordering of $Z_2$:
its midrank equals the midpoint of the corresponding latent-rank interval,
rather than the individual empirical rank of $Z_2$. 
Hence, DD provides two directly comparable quantities that probe latent regression asymmetry without requiring the explicit inversion of $g_1$ or $g_2$.

\subsection{Asymptotic uncertainty bounds}
We now establish how the underlying causal generating mechanism guarantees regression asymmetry. Under our CALM model, the effect noise $\varepsilon_2$ determines the deviation
of $Z_2$ from the deterministic mechanism $f(Z_1)$. Both the distributional
shape and the magnitude of $\varepsilon_2$ may affect the conditional
relationships in the two directions. To separate these two factors, we introduce a scale parameterization: let $\varepsilon$ be a real-valued random variable independent of
$\varepsilon_1$, and for any scale $\sigma>0$, define $\varepsilon_2 = \sigma\varepsilon$, where $\varepsilon$
determines the noise shape, whereas $\sigma$ controls its magnitude. We set $Z_2 = f(Z_1) + \sigma\varepsilon$ in our subsequent analysis.

\begin{lemma}[\normalfont \textbf{Non-Vanishing Anti-Causal Uncertainty}]
\label{lem:reverse_bound}
Consider data generated under the CALM model in Definition~\ref{def:model} and the noise scaling $\varepsilon_2 = \sigma\varepsilon$. Let $U = F_{Z_1}(Z_1)$ and $V = F_{Z_2}(Z_2)$ be the PIT transforms of the latent variables, and let $W = f(Z_1)$ be the noiseless latent effect. Then, for any noise magnitude $\sigma > 0$, the expected conditional variance of the cause rank given the effect rank satisfies:
\begin{equation}
    \mathbb{E}\!\left[\operatorname{Var}(U\mid V)\right] \ge \mathbb{E}\!\left[\operatorname{Var}(U\mid W)\right] = C_f > 0,
    \label{eq:reverse_uncertainty_lower_bound}
\end{equation}
where $C_f$ is a positive constant dependent on the function $f$ and the cause distribution $F_{Z_1}$, and is independent of $\sigma$.
\end{lemma}

This lemma establishes the fundamental physical barrier of anti-causal inference. Because the structural mechanism $f$ is non-injective (Assumption~\ref{ass:2}), multiple distinct cause values map to the same effect. Consequently, trying to reconstruct the cause $Z_1$ solely from the effect $Z_2$ suffers from an irreducible structural ambiguity. This lemma proves that \textit{even under a hypothetically perfect, zero-noise regime ($\sigma \rightarrow 0$), reverse prediction error can never be eliminated}. The lower bound $C_f > 0$ acts as a permanent mathematical wall, ensuring that the anti-causal direction always retains substantial unexplained variance.

In contrast to the anti-causal direction, predicting along the true causal direction is free from such structural ambiguity when exogenous noise is removed. The asymptotic convergence of forward prediction uncertainty under a vanishing noise scale is formally summarized in Lemma~\ref{lem:forward_uncertainty}.

\begin{lemma}[\normalfont \textbf{Vanishing Causal Uncertainty}]
\label{lem:forward_uncertainty}
Consider data generated under the CALM model in Definition~\ref{def:model} and $\varepsilon_2 = \sigma\varepsilon$. Let $U = F_{Z_1}(Z_1)$ and $V = F_{Z_2}(Z_2)$. As the effect noise magnitude $\sigma \rightarrow 0$, the expected conditional variance of the effect rank given the cause rank
vanishes asymptotically:
\begin{equation}
    \mathbb{E}\!\left[\operatorname{Var}(V\mid U)\right] \longrightarrow 0.
    \label{eq:vanishing_forward_uncertainty}
\end{equation}
\end{lemma}

Different from Lemma~\ref{lem:reverse_bound}, this lemma characterizes behavior along the true causal direction. Once the cause $Z_1$ is known, the effect $Z_2$ is governed entirely by the deterministic mechanism $f(Z_1)$ plus exogenous noise. As $\sigma$ shrinks, predicting the effect from the cause becomes infinitely precise. This lemma serves as the crucial counterpart to Lemma~\ref{lem:reverse_bound}: it proves that forward uncertainty can be arbitrarily minimized, setting the stage for strict directional asymmetry in low-to-moderate noise regimes.

\subsection{Identifiability results}
Rather than claiming observational identifiability in the unobserved latent space, Theorem~\ref{thm:latent_identifiability} first establishes an indelible \textit{asymmetric statistical signature} of causal directionality. As we formalize in Theorem~\ref{thm:observational_identifiability}, when the observed proxy variables are continuous, the coupling of this latent signature with the PIT rank-invariance of continuous monotone mappings elevates our criterion to an \textit{identifiability guarantee}.

\begin{theorem}[\normalfont \textbf{Asymmetric Signature of Latent Causality}]
\label{thm:latent_identifiability}
Consider data generated under the CALM model in Definition~\ref{def:model} and $\varepsilon_2 = \sigma\varepsilon$. Let $U = F_{Z_1}(Z_1)$ and $V = F_{Z_2}(Z_2)$ denote the PIT ranks of the latent variables. Assume the true underlying causal direction is $Z_1 \rightarrow Z_2$. Then, there exists a noise threshold $\sigma_0 > 0$ such that for all noise scales $0 < \sigma < \sigma_0$, we have:
\begin{equation}
    \rho_{Z_1\rightarrow Z_2}^{2} > \rho_{Z_2\rightarrow Z_1}^{2}.
    \label{eq:latent_identifiability}
\end{equation}
\end{theorem}

Theorem~\ref{thm:latent_identifiability} establishes the foundational decision rule for our causal discovery framework. It proves that the true causal direction always exhibits a strictly larger directional dependence than the anti-causal direction in the low-to-moderate noise regime. Simply put, regression along the true causal direction inherently explains a greater proportion of rank variance than reverse regression. While this inequality guarantees that the causal direction is distinct and asymmetric in the latent space ($Z_1, Z_2$), practical causal discovery must operate on observed proxy data ($X_1, X_2$). We address this bridge in Theorem~\ref{thm:observational_identifiability}.

\begin{theorem}[\normalfont \textbf{Identifiability in the Continuous Regimes}]
\label{thm:observational_identifiability}
Suppose the observed proxy variables $X_1 = g_1(Z_1)$ and $X_2 = g_2(Z_2)$ are generated under the CALM model in Definition~\ref{def:model}, where $g_1$ and $g_2$ are strictly monotone continuous functions, and the true underlying latent causal direction is $Z_1 \rightarrow Z_2$. For any noise scale $0 < \sigma < \sigma_0$ as governed by Theorem~\ref{thm:latent_identifiability}, we have the directional dependence measures on the observed variables:
\begin{equation}
    \rho_{X_1 \rightarrow X_2}^{2} > \rho_{X_2 \rightarrow X_1}^{2}.
    \label{eq:observational_inequality}
\end{equation}
\end{theorem}

Theorem~\ref{thm:observational_identifiability} bridges the gap between latent theory and real-world observed data. It proves that since DD operates strictly on ranks, the complex distortion introduced by $g_1$ and $g_2$ is washed away in the PIT space. As a result, simply comparing the DD score on raw observed continuous data gives us a mathematically sound and unique identification of the true causal direction between $Z_1$ and $Z_2$.
We now extend Theorem~\ref{thm:observational_identifiability} to mixed data. While categorical discretization partially obscures continuous rank information, this information loss vanishes asymptotically as the number of categories grows large, i.e., $k \to \infty$, preserving identifiability.

\begin{corollary}[\normalfont \textbf{Identifiability in the Mixed Regimes}]
\label{cor:mixed_asymptotic}
Suppose the observed proxy variables $X_1 = g_1(Z_1)$ and $X_2 = g_2(Z_2)$ are generated under the CALM model in Definition~\ref{def:model}, where $g_1$ is a strictly monotone continuous function and $g_2$ is a $k$-category discretization mapping, and the true underlying latent causal direction is $Z_1 \rightarrow Z_2$. Let $p_j = \mathbb{P}(X_2 = j)$ denote the marginal category probabilities. For any noise scale $0 < \sigma < \sigma_0$ as governed by Theorem~\ref{thm:latent_identifiability}, if the discretization refinement satisfies $\max_{0 \le j \le k-1} p_j \rightarrow 0$ as $k \rightarrow \infty$, we have the directional dependence measures on the observed mixed variables:
\begin{equation}
    \lim_{k \to \infty} \rho_{X_1 \rightarrow X_2}^{2} > \lim_{k \to \infty} \rho_{X_2 \rightarrow X_1}^{2}.
    \label{eq:mixed_asymptotic_inequality}
\end{equation}
\end{corollary}

While Corollary~\ref{cor:mixed_asymptotic} guarantees asymptotic identifiability as $k \to \infty$, practical causal discovery frequently involves coarse categorical variables, e.g., binary alarm states where $k=2$. In such finite-category regimes, coarse discretization severely compresses residual rank variance due to tied ranks, which may distort directional scores and trigger spurious causal reversals. To resolve this challenge, we characterize the variance discrepancy introduced by categorization and derive nonparametric correction terms that restore the true latent directions from observed mixed-modality data. 

\section{Practical Method}
In this section, we construct observable counterparts of the latent directional dependence measures from mixed-modality data $(X_1, X_2)$ to derive a practical causal discovery method. We first decompose each latent directional score $\rho^2_{\cdot}$ into an observable component $D$ and an unobserved discretization error $\Delta$. To operationalize this decomposition, we establish observable rank representations that allow us to consistently estimate $D$ from empirical data. Since the error term $\Delta$ depends on unobserved within-category rank variation and is not directly estimable, we develop nonparametric, interval-based correction terms that approximate $\Delta$ using observable marginal bounds. Finally, we present the full Algorithm~\ref{alg:proposed_method} with automatic modality detection.

\subsection{Latent-to-observed decomposition}
Suppose $X_1 = g_1(Z_1)$ is a continuous strictly monotone proxy and $X_2 = g_2(Z_2) \in \{0, 1, \ldots, k-1\}$ is an ordinal or categorical proxy discretized from $Z_2$. Let $U = F_{Z_1}(Z_1)$ and $V = F_{Z_2}(Z_2)$ denote the latent PIT ranks. Our goal is to estimate the latent directional dependence measures $\rho_{Z_1 \rightarrow Z_2}^{2}$ and $\rho_{Z_2 \rightarrow Z_1}^{2}$ using only the observed pairs $(X_1, X_2)$.

Because $X_2$ is a deterministic categorization of $Z_2$, the event $X_2 = j$ reveals only that the latent rank $V$ lies within some probability interval, obscuring its exact within-category location. Under squared loss, the optimal category-wise representative of $V$ is its conditional mean surrogate $\widetilde{V} := \mathbb{E}[V \mid X_2]$. Similarly, let $R := F_{X_1}(X_1)$ denote the continuous observable rank of $X_1$. 

Applying the law of total variance to the regression function $\mathbb{E}[U \mid V]$, we decompose the reverse latent directional dependence into an observable between-category component and an unobserved within-category error:
\begin{align}
    \rho_{Z_2 \rightarrow Z_1}^{2}
    &=
    \underbrace{
        12\operatorname{Var}\!\left(
            \mathbb{E}[R \mid X_2]
        \right)
    }_{D_{X_2 \rightarrow X_1}}
    +
    \underbrace{
        12\mathbb{E}\!\left[
            \operatorname{Var}\!\left(
                \mathbb{E}[U \mid V] \mid X_2
            \right)
        \right]
    }_{\Delta_{X_2 \rightarrow X_1}}.
    \label{eq:decomposition_21}
\end{align}
Similarly, by adding and subtracting the variance explained by the category surrogate $\widetilde{V}$, we decompose the forward latent directional dependence as:
\begin{equation}
\begin{aligned}
    \rho_{Z_1 \rightarrow Z_2}^{2}
    &=
    \underbrace{
        12\operatorname{Var}\!\left(
            \mathbb{E}[\widetilde{V} \mid R]
        \right)
    }_{D_{X_1 \rightarrow X_2}} \\
    &+
    \underbrace{
        12\Bigl\{
            \operatorname{Var}\!\left(
                \mathbb{E}[V \mid U]
            \right)
            -
            \operatorname{Var}\!\left(
                \mathbb{E}[\widetilde{V} \mid U]
            \right)
        \Bigr\}
    }_{\Delta_{X_1 \rightarrow X_2}}.
\end{aligned}
\label{eq:decomposition_12}
\end{equation}

\paragraph{Observable components.}
Both $D_{X_2 \rightarrow X_1}$ and $D_{X_1\rightarrow X_2}$ can be determined by the
joint distribution of $(X_1,X_2)$. The former measures the between-category
variation of the observable rank $R$, whereas the latter measures the
variation explained by regressing the rank surrogate $\widetilde{V}$ on $R$.

\paragraph{Discretization errors.}
$\Delta_{X_2 \rightarrow X_1}$ and $\Delta_{X_1 \rightarrow X_2}$ quantify the residual rank variation trapped within discrete categories. Since $\Delta$ is inestimable without latent information, directly comparing the uncorrected observable components $D_{X_1 \rightarrow X_2}$ versus $D_{X_2 \rightarrow X_1}$ can distort the asymmetric causal signature, particularly under coarse categorization.

\subsection{Observable rank representation} \label{sec:decomposition}
To compute the observable components $D_{X_2 \rightarrow X_1}$ and $D_{X_1 \rightarrow X_2}$ from empirical samples $\mathcal{D}$, we first establish observable rank representations for both modalities.

For the continuous proxy $X_1 = g_1(Z_1)$, because $g_1$ is strictly monotone, the observable rank $R = F_{X_1}(X_1)$ equals $U$ (if $g_1$ is increasing) or $1 - U$ (if $g_1$ is decreasing), preserving latent rank variation up to orientation. We estimate $R$ via normalized empirical ranks:

\begin{equation}
    \widehat{R}_i
    =
    \frac{\operatorname{rank}(x_{1,i}) - 1/2}{n},
    \qquad i = 1, \ldots, n.
    \label{eq:empirical_rank}
\end{equation}

For the categorical proxy $X_2$, based on its ordinal discretization mechanism defined in Eq.~\eqref{eq:discrete_model}, we introduce the cumulative marginal probabilities $q_j := F_{Z_2}(\tau_j)$. The latent PIT rank $V$ consequently satisfies $X_2 = j \iff q_j \le V < q_{j+1}$. Because $V$ is uniformly distributed on $[0,1]$, the optimal category-wise rank surrogate $\widetilde{v}_j := \mathbb{E}[V \mid X_2 = j]$ is precisely the probability interval midpoint:
\begin{equation}
    \widetilde{v}_j
    =
    \frac{q_j + q_{j+1}}{2},
    \qquad
    j = 0, \ldots, k-1.
    \label{eq:rank_midpoint}
\end{equation}
Given empirical category probabilities $\widehat{p}_j=\frac1n\sum_{i=1}^{n}\mathbb{I}(x_{2,i}=j)$, we estimate the rank boundaries as $\widehat{q}_j$ and construct the empirical category surrogate as $\widehat{\widetilde{v}}_j$:
\begin{align}
\widehat{q}_j
&= \sum_{\ell=0}^{j-1} \widehat{p}_\ell,
&
\widehat{\widetilde v}_j
&=
\frac{\widehat q_j+\widehat q_{j+1}}{2}.
\nonumber
\end{align}
Consequently, for each individual sample $i$ with an observed category $x_{2,i}$, its corresponding empirical rank surrogate value is naturally mapped as $\widehat{\widetilde{v}}_{x_{2,i}}$.

With the sample-level rank representations $\widehat{R}_i$ and $\widehat{\widetilde{v}}_{x_{2,i}}$  established, we estimate the observable components $D$.
For the \textit{reverse direction}, we use category-wise aggregation. Let $\mathcal{I}_j = \{i \mid x_{2,i} = j\}$ denote the index set of samples in category $j$, and $n_j = \vert{}\mathcal{I}_j\vert{}$. Then,
\begin{equation}
    \widehat{D}_{X_2 \rightarrow X_1} = 12 \sum_{j=0}^{k-1} \frac{n_j}{n} \left( \frac{1}{n_j} \sum_{i \in \mathcal{I}_j} \widehat{R}_i - \frac{1}{n} \sum_{i=1}^{n} \widehat{R}_i \right)^2.
    \label{eq:d_reverse}
\end{equation}

For the \textit{forward direction}, we apply simple equal-frequency binning~\cite{nobel1996histogram} to the continuous rank $\widehat{R}$. Let $\mathcal{B}_b$ denote the index set of samples falling into the $b$-th bin, and $n_b = \vert{}\mathcal{B}_b\vert{}$. We have
\begin{equation}
    \widehat{D}_{X_1 \rightarrow X_2} = 12 \sum_b \frac{n_b}{n} \left( \frac{1}{n_b} \sum_{i \in \mathcal{B}_b} \widehat{\widetilde{v}}_{x_{2,i}} - \frac{1}{n} \sum_{i=1}^n \widehat{\widetilde{v}}_{x_{2,i}} \right)^2.
    \label{eq:d_forward}
\end{equation}

\subsection{Interval-based correction terms}
Discretization may cause the observable components $D$ to differ from the latent dependence $\rho^2$. We therefore derive interval-based corrections
for both directions.

\paragraph{Forward direction correction.}
The latent rank $V$ given the observed category $X_2 = j$ follows a uniform distribution on the interval $[q_j, q_{j+1})$. Due to this uniformity, the deviation between the square root of the true latent dependence and the observable component can be bounded by a radius $r_{X_2}$ determined by the marginal category probabilities:
\begin{equation}
\left| \sqrt{\rho_{Z_1\rightarrow Z_2}^{2}} - \sqrt{D_{X_1\rightarrow X_2}} \right| \le r_{X_2},  
\label{eq:forward_observable_bound}
\end{equation}
where $r_{X_2} = \left( \sum_{j=0}^{k-1} p_j^3 \right)^{1/2}.$ Since $\rho^2$ must strictly lie within $[0, 1]$, we construct the valid theoretical lower bound $L$ and upper bound $U$ by truncating the uncertainty interval:
\begin{align}
L_{X_1\rightarrow X_2}
&=
\left(
\max\{0,\sqrt{D_{X_1\rightarrow X_2}}-r_{X_2}\}
\right)^2,
\nonumber\\
U_{X_1\rightarrow X_2}
&=
\left(
\min\{1,\sqrt{D_{X_1\rightarrow X_2}}+r_{X_2}\}
\right)^2 .
\label{eq:forward_bounds}
\end{align}

Without further priors on the unobserved within-category distribution, the most robust point estimate for the true dependence is the midpoint of this valid theoretical interval. Therefore, we define the forward correction term $\widehat{\Delta}_{X_1 \rightarrow X_2}$ as the difference between the empirical interval midpoint and the uncorrected empirical component $\widehat{D}_{X_1 \rightarrow X_2}$:
\begin{align}
\widehat{\Delta}_{X_1\rightarrow X_2}
&=
\frac{
\widehat L_{X_1\rightarrow X_2}
+
\widehat U_{X_1\rightarrow X_2}
}{2}
-
\widehat D_{X_1\rightarrow X_2},
\label{eq:estimated_corrections}
\end{align}
where $\widehat{L}$ and $\widehat{U}$ are computed using the empirical probability estimates $\widehat{p}_j$ and the established $\widehat{D}_{X_1 \rightarrow X_2}$ from Eq.~\eqref{eq:d_forward}.

\paragraph{Reverse direction correction.}
The unobserved discretization error $\Delta_{X_2 \rightarrow X_1}$ is non-negative. Moreover, since the total latent dependence is bounded by $\rho_{X_2 \rightarrow X_1}^{2} \le 1$, the maximum possible error is naturally bounded by the residual variance:
\begin{equation}
0 \le \Delta_{X_2\rightarrow X_1} \le 1 - D_{X_2\rightarrow X_1}.
\label{eq:reverse_error_range}
\end{equation}
To heuristically estimate this correction, we distribute the maximum residual variance across the $k$ categories, as a finer resolution (larger $k$) implies less discretization loss. Using the midpoint expectation principle similar to the forward direction, we formulate the reverse correction term as:
\begin{align}
\widehat{\Delta}_{X_2\rightarrow X_1}
&=
\frac{
1-\widehat D_{X_2\rightarrow X_1}
}{2k}.
\label{eq:estimated_corrections2}
\end{align}

The final corrected directional dependence estimates are obtained by augmenting the observable components with their respective interval-based correction terms:
\begin{align}
\widehat{\rho}_{X_1\rightarrow X_2}^{\,2}
&=
\widehat D_{X_1\rightarrow X_2}
+
\widehat{\Delta}_{X_1\rightarrow X_2},
\nonumber\\
\widehat{\rho}_{X_2\rightarrow X_1}^{\,2}
&=
\widehat D_{X_2\rightarrow X_1}
+
\widehat{\Delta}_{X_2\rightarrow X_1},
\label{eq:corrected_directional_estimates}
\end{align}
These scores account for both observable variations and latent information loss, serving as the definitive metrics to determine the causal direction.

We next establish conditions under which these interval-based
corrections preserve the latent causal ordering. Let $E_{X_1\rightarrow X_2}(\sigma)$ and $E_{X_2\rightarrow X_1}(\sigma)$ denote the absolute errors of the population corrected scores in Eq.~\eqref{eq:corrected_directional_estimates} relative to their latent counterparts. By Eq.~\eqref{eq:forward_bounds}, the midpoint rule gives $E_{X_1\rightarrow X_2}(\sigma) \le H(\sigma) := (U_{X_1\rightarrow X_2} - L_{X_1\rightarrow X_2})/2$.

\begin{theorem}[\normalfont \textbf{Consistency of Corrected Scores}]
\label{thm:Causal Consistency of Corrected_Scores}
For fixed $k$ and true causal direction $Z_i \rightarrow Z_j$, suppose $H(\sigma)$ and $E_{X_2\rightarrow X_1}(\sigma)$ admit limits as $\sigma \rightarrow 0$ satisfying $H(0) + E_{X_2\rightarrow X_1}(0) < 12C_f$ (with $C_f$ from Lemma~\ref{lem:reverse_bound}). Given consistent empirical component estimators for sufficiently small $\sigma > 0$, there exists $\sigma_k > 0$ such that for every $0 < \sigma < \sigma_k$,
\begin{equation}
    \lim_{n\rightarrow\infty}
    \mathbb{P}\!\left(
        \widehat{\rho}^{\,2}_{X_i\rightarrow X_j}
        >
        \widehat{\rho}^{\,2}_{X_j\rightarrow X_i}
    \right) = 1.
    \label{eq:corrected_direction_consistency}
\end{equation}
\end{theorem}


\begin{algorithm}[tb]
\caption{Bivariate Causal Latent Mixed Model (\textsc{CALM})}
\label{alg:proposed_method}
\textbf{Input}: Dataset
$\mathcal{D}=\{(x_{1i},x_{2i})\}_{i=1}^{n}$,
$\mathtt{mixed}\in\{\texttt{true},\texttt{false}\}$,
threshold $\delta$\\
\textbf{Output}: Estimated causal direction $\widehat{\mathcal{G}}$
\begin{algorithmic}[1]

\IF{$\mathtt{mixed}=\texttt{false}$}
    \STATE Compute $\widehat{C}(X_1)$ and $\widehat{C}(X_2)$
    \IF{$\min\{\widehat{C}(X_1),\widehat{C}(X_2)\}>\delta$}
        \STATE Compute normalized ranks
        $\widehat{R}^{X_1}$ and $\widehat{R}^{X_2}$
        \STATE Estimate
        $\widehat{\rho}_{X_1\rightarrow X_2}^{\,2}$ and
        $\widehat{\rho}_{X_2\rightarrow X_1}^{\,2}$
        by nonparametric rank regression
    \ELSE
        \STATE \mbox{$
        (\widehat{\rho}^{\,2}_{X_1\to X_2},
        \widehat{\rho}^{\,2}_{X_2\to X_1})
        \leftarrow
        \textsc{COCALM}(X_1,X_2)
        $}
    \ENDIF
\ELSE
    \STATE \mbox{$
    (\widehat{\rho}^{\,2}_{X_1\to X_2},
    \widehat{\rho}^{\,2}_{X_2\to X_1})
    \leftarrow
    \textsc{COCALM}(X_1,X_2)
    $}
\ENDIF

\IF{$\widehat{\rho}_{X_1\rightarrow X_2}^{\,2}
>
\widehat{\rho}_{X_2\rightarrow X_1}^{\,2}$}
    \STATE \textbf{return}
    $\widehat{\mathcal{G}}=X_1\rightarrow X_2$
\ELSE
    \STATE \textbf{return}
    $\widehat{\mathcal{G}}=X_2\rightarrow X_1$
\ENDIF
\end{algorithmic}
\end{algorithm}

\begin{algorithm}[tb]
\caption{Continuous--Ordinal CALM (\textsc{COCALM})}
\label{alg:cocalm}
\textbf{Input}: Continuous variable $\mathrm{Cont}$,
ordinal variable $\mathrm{Ord}$\\
\textbf{Output}: $(\widehat{\rho}_{X_1\rightarrow X_2}^{\,2},
\widehat{\rho}_{X_2\rightarrow X_1}^{\,2})$
\begin{algorithmic}[1]

\STATE Set $(X_1,X_2)\leftarrow(\mathrm{Cont},\mathrm{Ord})$
\STATE Compute
$\widehat{D}_{X_1\rightarrow X_2}$ and
$\widehat{D}_{X_2\rightarrow X_1}$
using Eq.~(\ref{eq:d_reverse})(\ref{eq:d_forward})
\STATE Compute
$\widehat{\Delta}_{X_1\rightarrow X_2}$ and
$\widehat{\Delta}_{X_2\rightarrow X_1}$
using Eq.~(\ref{eq:estimated_corrections})(\ref{eq:estimated_corrections2})
\STATE Set
$\widehat{\rho}_{X_1\rightarrow X_2}^{\,2}
=
\widehat{D}_{X_1\rightarrow X_2}
+
\widehat{\Delta}_{X_1\rightarrow X_2}$
and
$\widehat{\rho}_{X_2\rightarrow X_1}^{\,2}
=
\widehat{D}_{X_2\rightarrow X_1}
+
\widehat{\Delta}_{X_2\rightarrow X_1}$
\STATE \textbf{return}
$(\widehat{\rho}_{X_1\rightarrow X_2}^{\,2},
\widehat{\rho}_{X_2\rightarrow X_1}^{\,2})$

\end{algorithmic}
\end{algorithm}

\subsection{Our CALM Algorithm}
\label{sec:algorithm_complexity}
Our complete \textsc{CALM} algorithm is summarized in Algorithms~\ref{alg:proposed_method} and~\ref{alg:cocalm}. To seamlessly accommodate real-world applications where the exact variable types are unknown \textit{a priori}, we additionally design a relative continuity score to automatically evaluate the continuity level of the given data.

For each variable $X_s$, $s\in\{1,2\}$, we define
\begin{equation}
\widehat C(X_s)
=
\frac{\widehat H(X_s)}{\log n},
\label{eq:relative_continuity}
\end{equation}
where $\widehat H(X_s)
=-\sum_{r=1}^{m_s}\widehat p_{sr}\log \widehat p_{sr}$, $m_s$ is the number of distinct values and $\widehat p_{sr}$ is the
empirical probability of the $r$-th value. A larger $\widehat C$
indicates a more continuous variable. 

\section{Experiments}

\begin{figure}[t]
  \centering
    \includegraphics[width=\columnwidth]{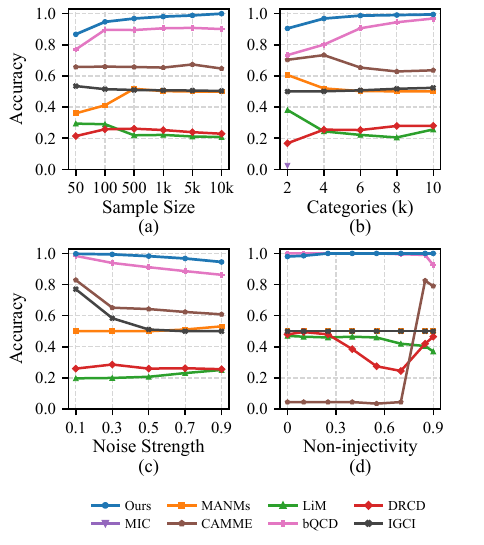}
  \caption{Performance comparison of various methods under different experimental settings.}
  \label{fig:sensitivity}
\end{figure}

\subsection{Synthetic data}
\paragraph{Datasets.} Synthetic datasets are generated via a latent Additive Noise Model (ANM)~\cite{hoyer2009nonlinear}. In the latent space, the continuous cause variable $Z_1 = \varepsilon_1 \sim \mathcal{N}(0, 1)$ drives the effect variable $Z_2 = f(Z_1) + \sigma \varepsilon$. We map $Z_1$ directly to the observed continuous variable $X$ and discretize $Z_2$ into the ordinal variable $Y$ (and symmetrically for the reverse direction) using a random imbalanced discretization mechanism, where category weights fluctuate up to $\pm 20\%$ around $1/k$. Our benchmark systematically covers: (1) Sample sizes $n \in \{50, 100, 500, 1000, 5000, 10000\}$; (2) Categories $k \in \{2, 4, 6, 8, 10\}$; (3) Standardized causal functions $f$ (Quadratic, Cubic, Quartic, Sine); (4) Standardized effect noise distributions $\varepsilon$ (Gaussian, Laplace, Exponential, Uniform) with base scale $\sigma=0.5$ and varied scales $\sigma \in \{0.1, 0.3, 0.5, 0.7, 0.9\}$; (5) Effective non-injectivity degrees $\nu(\lambda) \in [0.0, 0.9]$, controlled via $\lambda$ in $f_\lambda(z) = z^3 - \lambda z$, where $\nu(\lambda) = 2\Phi(2\sqrt{\lambda/3}) - 1$ under $Z \sim \mathcal{N}(0, 1)$. We conduct four single-factor controlled studies (varying $n$ at $k=6$, $k$ at $n=1000$, $\sigma$, and $\nu(\lambda)$) with 100 balanced repetitions each. All experiments are conducted on a workstation equipped with an 11th Gen Intel Core i7-11700K CPU @ 3.60GHz and Intel UHD Graphics 750.

\paragraph{Baselines.} 
We compare CALM with DRCD~\cite{maeda2025density},
LiM~\cite{zeng2022causal}, MIC~\cite{wei2018mixed},
MANMs~\cite{yao2025causal}, CAMME~\cite{zhang2018causal},
IGCI~\cite{janzing2012information}, and
bQCD~\cite{tagasovska2020distinguishing}. CAMME is reimplemented; IGCI and
bQCD are adapted to mixed data; the other implementations follow DRCD.
We report direction-identification accuracy, counting runtime errors and
undecided outputs as incorrect and excluding only inapplicable settings.

\begin{table}[!t]
    \centering
    \setlength{\tabcolsep}{1mm}
    \renewcommand{\arraystretch}{1.12}
    {\small
    \begin{tabular*}{\columnwidth}
    {@{\extracolsep{\fill}}ccccccc@{}}
        \toprule
        \textbf{CALM} & CAMME & IGCI & bQCD & DRCD & MANMs & LiM \\
        \midrule
        \textbf{0.536} & 0.594 & 0.816 & 10.667
        & 80.380 & 194.710 & 246.298 \\
        \bottomrule
    \end{tabular*}
    }
    \caption{Mean runtime (ms) with $n=1000$ and $k=6$.
    Lower values indicate greater computational efficiency.}
    \label{tab:runtime_comparison}
\end{table}
\begin{table}[!t]
    \centering
    \renewcommand{\arraystretch}{1.12}
    {\small
    \begin{tabular*}{\columnwidth}
    {@{\extracolsep{\fill}}lcc@{}}
        \toprule
        True direction
        & $\widehat{\rho}^{\,2}_{X_1\to X_2}$
        & $\widehat{\rho}^{\,2}_{X_2\to X_1}$ \\
        \midrule
        $Z_1\to Z_2$
        & $\mathbf{0.511\pm0.171}$
        & $0.204\pm0.094$ \\

        $Z_2\to Z_1$
        & $0.271\pm0.112$
        & $\mathbf{0.398\pm0.184}$ \\

        Overall
        & $0.391\pm0.188$
        & $0.301\pm0.175$ \\
        \bottomrule
    \end{tabular*}
    }
    \caption{Directional-dependence scores (mean $\pm$ SD).
    Bold values denote the score aligned with the true causal direction.}
    \label{tab:correction_metrics}
\end{table}

\paragraph{Results.} 
Figure~\ref{fig:sensitivity}(a) shows strong sample efficiency: at $k=6$,
CALM approaches 100\%, while bQCD plateaus around 90\%, CAMME around 65\%,
IGCI and MANMs around 50\%, and DRCD and LiM below 30\%. Under coarse
discretization ($k=2,4$), CALM remains above 90\%, whereas bQCD drops to
73\%--80\% (Figure~\ref{fig:sensitivity}(b)). Across noise scales, CALM stays
above 94\%, while bQCD declines to 86\% and IGCI approaches 50\%
(Figure~\ref{fig:sensitivity}(c)). As non-injectivity increases, CALM rises
from nearly 98\% to 100\%, while bQCD drops to 93\% and IGCI/MANMs remain near
50\% (Figure~\ref{fig:sensitivity}(d)). 
Additional stress tests are reported in Appendix~\ref{app:synthetic_experiments}.

Table~\ref{tab:runtime_comparison} shows that CALM requires 0.536 ms,
comparable to CAMME (0.594 ms) and IGCI (0.816 ms), about $20\times$ faster
than bQCD and over two orders of magnitude faster than DRCD, MANMs, and LiM. Table~\ref{tab:correction_metrics} confirms directional asymmetry, while Figure~\ref{fig:combined_results}(a) shows that both directional MSEs approach
zero as $k$ increases, supporting the correction's approximation of latent
dependence.

\subsection{Real-world data}

\paragraph{Datasets.} We evaluate our method on the Cause-Effect Pairs benchmark dataset \cite{Mooij2016DistinguishingCF}. Following the official evaluation protocol, we report the \textit{Overall Weighted Accuracy}. We benchmark our method against baselines across varying thresholds $\delta \in [0.4, 0.8]$.

\begin{figure}[t]
    \centering
    \includegraphics[width=\columnwidth]{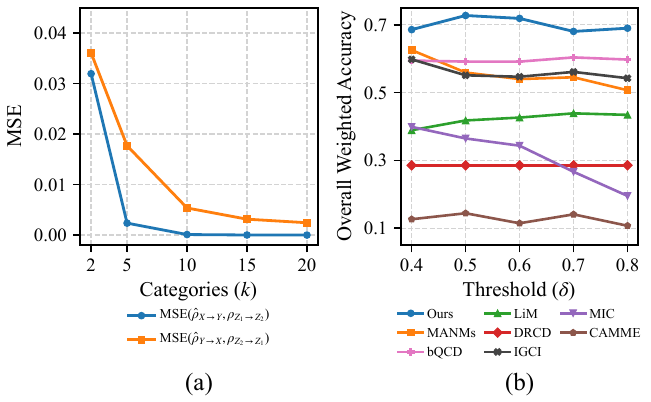}
    \caption{(a) Mean Squared Error (MSE) of causal direction identification across different numbers of categories ($k$). (b) Overall weighted accuracy under different thresholds ($\delta$).}
    \label{fig:combined_results}
\end{figure}

\paragraph{Results.} 
In Figure~\ref{fig:combined_results}(b), CALM reaches 72.71\% at
$\delta=0.5$ and remains between 68\% and 73\%. bQCD stays around 59\%--60\%,
IGCI ranges from 54\% to 60\%, MANMs declines from approximately 63\% to 51\%,
and the remaining methods stay below 45\%. Type-stratified results are provided in Appendix~\ref{app:real_world_experiments}. These results support the practical benefit
of non-injectivity and interval correction on mixed data.

\section{Conclusions}

In this work, we introduced CALM for identifying latent causal directions from strictly bivariate mixed observations. Under independent noise, a non-injective causal mechanism, and a sufficiently small noise scale, we showed that the true causal direction exhibits stronger directional dependence in the probability integral transform space. By linking this latent asymmetry to observable rank information and characterizing the loss caused by ordinal discretization, we developed a correction-based estimator that requires neither latent-variable recovery nor multiple proxies. Experiments on synthetic data and the real-world benchmark demonstrate that CALM provides accurate, efficient, and robust causal direction identification. Future work will extend the framework to multivariate settings, more general measurement mechanisms, and latent confounding.

\newpage
\section*{Acknowledgments}
This work was supported by the National Key Research and Development Program (2024YFD2100700), National Natural Science Foundation of China (62606022), Beijing Natural Science Foundation (4264116), Research Foundation for Youth Scholars of Beijing Technology and Business University (RFYS2025) and General Project of Science and Technology Program of Beijing Municipal Education Commission (KM202410011016). This work was supported by the Open Fund of the State Key Laboratory of AI Safety (Grant No. [2026-18]).

\bibliography{aaai2027}

\clearpage
\onecolumn

\pagestyle{plain}
\setcounter{page}{1}
\begin{center}
{\large\bfseries APPENDIX}
\end{center}
\vspace{8pt}

\newcommand{\appgap}{\vspace{5pt}}

\newcommand{\appitem}[3]{%
\par
\appgap
\noindent
\makebox[2.8em][l]{\textbf{#2}}
\textbf{#3}
\leaders\hbox to 0.6em{\hss.\hss}\hfill
\makebox[2em][r]{#1}
\par
}

\newcommand{\appsubitem}[3]{%
\par
\vspace{3pt}
\noindent
\hspace*{1.8em}
\makebox[3.5em][l]{\textbf{#2}}
#3
\leaders\hbox to 0.6em{\hss.\hss}\hfill
\makebox[2em][r]{#1}
\par
}

\appitem{\pageref{moti_ex}}{A}{Related Work}
\appsubitem{1}{A.1}{Causal discovery on observed homogeneous data}
\appsubitem{1}{A.2}{Causal discovery on observed mixed-type data}
\appsubitem{2}{A.3}{Causal discovery on latent variables}

\appitem{\pageref{app:proofs}}{B}{Proofs}
\appsubitem{2}{B.1}{Proof of Lemma 1}
\appsubitem{3}{B.2}{Proof of Lemma 2}
\appsubitem{4}{B.3}{Proof of Theorem 3}
\appsubitem{5}{B.4}{Proof of Theorem 4}
\appsubitem{6}{B.5}{Proof of Corollary 1}
\appsubitem{8}{B.6}{Proof of the latent-to-observed decompositions}
\appsubitem{10}{B.7}{Proof of the forward observable bound}
\appsubitem{\pageref{app:proof_thm5}}{B.8}{Proof of Theorem 5}

\appitem{\pageref{app:algorithmic_details}}{C}{Algorithmic Details}
\appsubitem{\pageref{app:algorithmic_details}}{C.1}{Modality determination}
\appsubitem{\pageref{app:continuous_continuous_estimation}}{C.2}{Continuous--continuous estimation}
\appsubitem{13}{C.3}{Continuous--ordinal estimation}
\appsubitem{15}{C.4}{Scope and limitation for ordinal--ordinal data}

\appitem{\pageref{app:computational_complexity}}{D}{Computational Complexity}

\appitem{\pageref{app:experimental_results}}{E}{Experimental Results}
\appsubitem{\pageref{app:synthetic_experiments}}{E.1}{Synthetic experiments}
\appsubitem{\pageref{app:real_world_experiments}}{E.2}{Real-world experiments}

\appendix
\setcounter{secnumdepth}{2}
\vspace{10mm}

\section{Related Work}
\label{moti_ex}

\subsection{Causal discovery on observed homogeneous data}
Identifying causal direction from purely observational data requires breaking the symmetry of the joint distribution. In continuous domains, this is classically achieved by exploiting specific independence properties. For instance, non-linear Additive Noise Models (ANMs) \cite{hoyer2009nonlinear, peters2014causal} break symmetry by assuming independence between the cause and the additive noise term. On a broader level, the Independent Causal Mechanisms principle \cite{janzing2012information} achieves identifiability by exploiting the algorithmic independence between the marginal distribution of the cause and the conditional distribution of the effect. Recent work extends this asymmetry beyond conditional means to capture broader distributional properties, enabling causal discovery through conditional quantiles \cite{tagasovska2020distinguishing}, conditionally parametric models \cite{bodik2025identifiability}, and copula-based directional dependencies \cite{kim2008copula, garcin2026directional}, which relax rigid marginal assumptions. While analogous non-invertible mapping principles have been established for purely discrete spaces \cite{peters2009causal}, the formulations of these asymmetry metrics implicitly assume homogeneous data spaces. This inherently limits their applicability in settings where continuous and discrete variables co-occur.

\subsection{Causal discovery on observed mixed-type data}
Jointly modeling continuous and discrete variables poses statistical challenges due to their differing information capacities. Existing approaches for mixed-type data generally fall into three paradigms: constraint-based methods, score-based approaches, and functional causal models (FCMs). Constraint-based methods circumvent joint modeling by employing non-parametric techniques, such as kernel alignment or adaptive permutations, to construct specialized conditional independence tests for mixed data \cite{tsagris2018constraint, handhayani2020kernel, zan2022conditional}. Score-based approaches, on the other hand, attempt to force heterogeneous data into a unified evaluation space, either by designing locally consistent mixed scores or by leveraging extended rank likelihoods within semiparametric Copula PC frameworks \cite{andrews2019learning, li2022hybrid, cui2019learning}. Lastly, FCMs secure identifiability by imposing explicit parametric generating mechanisms, ranging from mixed LiNGAM extensions to non-Euclidean tensor regressions \cite{zeng2022causal, qin2023learning, wang2025causal}. While these three paradigms elegantly resolve the algorithmic complexities of mixed-data calculations, they share a critical inductive bias: they uniformly treat discrete variables as intrinsically categorical entities directly at the observational layer, largely ignoring the underlying physical mechanisms that generate them. This critical oversight necessitates a paradigm shift towards latent variable perspectives.

\subsection{Causal discovery on latent variables}
While many existing methods primarily infer causal relations among observable variables, a growing body of literature focuses on discovering causal structures among latent variables from measured indicators. Foundational work \cite{silva2006learning} established the identifiability of linear latent variable models, which has recently been advanced by leveraging non-Gaussianity, such as Triad constraints \cite{cai2019triad} and Generalized Independent Noise (GIN) conditions \cite{xie2020generalized, xie2022identification}, rank-based covariance~\cite{dong2024versatile} or tensor-rank decomposition properties \cite{chen2025identification}. However, these latent discovery frameworks predominantly assume linear or purely continuous measurement models.

In contrast, real-world physical mechanisms often operate between continuous latent constructs, yielding discrete or mixed observations via non-linear monotonic or thresholded transformations. Direct copula modeling on such discrete observations causes fundamental non-identifiability \cite{geenens2020copula}, establishing the necessity of latent continuous formulations \cite{cui2019learning, cordoni2023consistent, zhao2025statistical}. Although previous studies~\cite{chen2017learning} have empirically observed that continuous-to-discrete discretization degrades structure learning accuracy, a formal theoretical quantification of this asymmetry signal loss remains an open problem. To bridge this exact gap, our work bypasses the non-identifiability at the discrete observational layer by grounding the causal mechanisms in a continuous latent space. Rather than merely proposing a novel metric, we provide a rigorous theoretical quantification of the signal decay introduced by discretization, mathematically justifying the empirical bottlenecks encountered in mixed-type causal discovery.

\section{Proofs}
\label{app:proofs}

\subsection{Proof of Lemma 1}
\noindent\textit{Proof.}
Let
\[
    m(W)
    =
    \mathbb{E}[U\mid W].
\]
Since $U$ and $W$ are functions of $Z_1$, while the effect noise is
independent of $Z_1$, the conditional distribution of $V$ given $(U,W)$
depends only on $W$. Thus,
\[
    U\perp V\mid W.
\]
It follows from the tower property that
\begin{align}
    \mathbb{E}[U\mid V]
    &=
    \mathbb{E}\!\left[
        \mathbb{E}[U\mid W,V]\mid V
    \right] \nonumber\\
    &=
    \mathbb{E}\!\left[
        \mathbb{E}[U\mid W]\mid V
    \right] \nonumber\\
    &=
    \mathbb{E}[m(W)\mid V].
    \label{eq:reverse_conditional_expectation}
\end{align}
By conditional Jensen's inequality,
\[
    \mathbb{E}\!\left[
        \bigl(\mathbb{E}[m(W)\mid V]\bigr)^2
    \right]
    \le
    \mathbb{E}[m(W)^2].
\]
Moreover,
\[
    \mathbb{E}\!\left[
        \mathbb{E}[m(W)\mid V]
    \right]
    =
    \mathbb{E}[m(W)]
    =
    \mathbb{E}[U].
\]
Therefore,
\begin{equation}
    \operatorname{Var}\!\left(
        \mathbb{E}[U\mid V]
    \right)
    \le
    \operatorname{Var}\!\left(
        \mathbb{E}[U\mid W]
    \right).
    \label{eq:explained_variance_contraction}
\end{equation}
Applying the law of total variance to $U$ conditional on $V$ and $W$,
respectively, gives
\begin{align}
    \mathbb{E}\!\left[
        \operatorname{Var}(U\mid V)
    \right]
    &=
    \operatorname{Var}(U)
    -
    \operatorname{Var}\!\left(
        \mathbb{E}[U\mid V]
    \right) \nonumber\\
    &\ge
    \operatorname{Var}(U)
    -
    \operatorname{Var}\!\left(
        \mathbb{E}[U\mid W]
    \right) \nonumber\\
    &=
    \mathbb{E}\!\left[
        \operatorname{Var}(U\mid W)
    \right].
    \label{eq:reverse_variance_comparison}
\end{align}

It remains to prove that the right-hand side is strictly positive.
For $j\in\{1,2\}$, let
\[
    z_{1,j}(w)
    =
    \left(f|_{J_j}\right)^{-1}(w),
    \qquad w\in\mathcal{B},
\]
denote the two inverse branches specified in Assumption~2. Define
\[
    u_j(w)
    =
    F_{Z_1}\!\left(z_{1,j}(w)\right).
\]
Since $J_1$ and $J_2$ are disjoint, the two preimages are distinct:
\[
    z_{1,1}(w)\neq z_{1,2}(w).
\]
The invertibility of $F_{Z_1}$ therefore implies
\[
    u_1(w)\neq u_2(w),
    \qquad w\in\mathcal{B}.
\]

By the one-dimensional change-of-variables formula, the contribution of
branch $J_j$ to the distribution of $W$ has density
\begin{equation}
    g_j(w)
    =
    \frac{
        p_{Z_1}\!\left(z_{1,j}(w)\right)
    }{
        \left|f'\!\left(z_{1,j}(w)\right)\right|
    },
    \qquad w\in\mathcal{B}.
    \label{eq:branch_density}
\end{equation}
Assumptions~1 and~2 imply that
\[
    g_j(w)>0,
    \qquad
    j\in\{1,2\},
    \quad
    w\in\mathcal{B}.
\]
Consequently, for almost every $w\in\mathcal{B}$, the conditional
distribution of $Z_1$ given $W=w$ assigns positive weights
$\pi_1(w)$ and $\pi_2(w)$ to the two preimages
$z_{1,1}(w)$ and $z_{1,2}(w)$, respectively. Any additional preimages of
$w$ can only add further conditional mass and do not remove these two
positive branch weights.

The conditional distribution of $U$ given $W=w$ therefore assigns positive
probabilities to the two distinct values $u_1(w)$ and $u_2(w)$. Using the
pairwise representation of variance,
\[
    \operatorname{Var}(U\mid W=w)
    \ge
    \pi_1(w)\pi_2(w)
    \bigl(u_1(w)-u_2(w)\bigr)^2
    >
    0
\]
for almost every $w\in\mathcal{B}$. Furthermore, since the branch densities
$g_1$ and $g_2$ are positive on the interval $\mathcal{B}$, we have
\[
    \mathbb{P}(W\in\mathcal{B})>0.
\]
It follows that
\begin{equation}
    C_f
    :=
    \mathbb{E}\!\left[
        \operatorname{Var}(U\mid W)
    \right]
    >
    0.
\end{equation}
Finally, $U$ and $W=f(Z_1)$ depend only on $f$ and the distribution of
$Z_1$. Hence, $C_f$ is independent of the noise scale $\sigma$. Combining
this fact with Eq.~(\ref{eq:reverse_variance_comparison}) completes the proof.
\hfill$\square$

\subsection{Proof of Lemma 2}
\noindent\textit{Proof.}
Let
\[
    W=f(Z_1)
\]
and let $H$ denote the cumulative distribution function of $W$. For each
$\sigma>0$, let $F_{\sigma}$ denote the cumulative distribution function of
$Z_2=W+\sigma\varepsilon$. For clarity within this proof, write
\[
    V_{\sigma}
    =
    F_{\sigma}(Z_2).
\]

Since $\varepsilon$ is real-valued,
\[
    \sigma\varepsilon
    \longrightarrow
    0
    \qquad\text{almost surely}
\]
as $\sigma\rightarrow0$. Therefore,
\begin{equation}
    Z_2
    =
    W+\sigma\varepsilon
    \longrightarrow
    W
    \qquad\text{almost surely}.
    \label{eq:z2_converges_w}
\end{equation}
By Assumption~\ref{ass:2}, the distribution of
$W=f(Z_1)$ is atomless. Hence, its cumulative
distribution function $H$ is continuous.
Since $Z_2$ converges in distribution to $W$,
we have
\begin{equation}
    \sup_{z\in\mathbb{R}}
    \left|
        F_{\sigma}(z)-H(z)
    \right|
    \longrightarrow
    0.
    \label{eq:cdf_uniform_convergence}
\end{equation}

Define the limiting copula variable as
\[
    V_0
    =
    H(W).
\]
Then
\begin{align}
    |V_{\sigma}-V_0|
    &=
    \left|
        F_{\sigma}(Z_2)-H(W)
    \right| \nonumber\\
    &\le
    \left|
        F_{\sigma}(Z_2)-H(Z_2)
    \right|
    +
    \left|
        H(Z_2)-H(W)
    \right| \nonumber\\
    &\le
    \sup_{z\in\mathbb{R}}
    \left|
        F_{\sigma}(z)-H(z)
    \right|
    +
    \left|
        H(Z_2)-H(W)
    \right|.
    \label{eq:v_convergence_bound}
\end{align}
The first term on the right-hand side converges to zero by
Eq.~(\ref{eq:cdf_uniform_convergence}). The second term converges to zero
almost surely by Eq.~(\ref{eq:z2_converges_w}) and the continuity of $H$.
Consequently,
\[
    V_{\sigma}
    \longrightarrow
    V_0
    \qquad\text{almost surely}.
\]
Since $V_{\sigma},V_0\in[0,1]$, the dominated convergence theorem gives
\begin{equation}
    \mathbb{E}\!\left[
        (V_{\sigma}-V_0)^2
    \right]
    \longrightarrow
    0.
    \label{eq:v_l2_convergence}
\end{equation}

By Assumption~1, $F_{Z_1}$ is invertible on the support of $Z_1$. Hence,
\[
    Z_1
    =
    F_{Z_1}^{-1}(U)
\]
almost surely, and therefore
\[
    V_0
    =
    H(W)
    =
    H\!\left(
        f\!\left(F_{Z_1}^{-1}(U)\right)
    \right).
\]
Thus, $V_0$ is measurable with respect to $U$.

The conditional expectation $\mathbb{E}[V_{\sigma}\mid U]$ is the
mean-square optimal predictor of $V_{\sigma}$ among all measurable functions
of $U$. Since $V_0$ is such a function, we obtain
\begin{align}
    \mathbb{E}\!\left[
        \operatorname{Var}(V_{\sigma}\mid U)
    \right]
    &=
    \mathbb{E}\!\left[
        \left(
            V_{\sigma}
            -
            \mathbb{E}[V_{\sigma}\mid U]
        \right)^2
    \right] \nonumber\\
    &\le
    \mathbb{E}\!\left[
        (V_{\sigma}-V_0)^2
    \right].
    \label{eq:forward_prediction_bound}
\end{align}
Combining Eqs.~(\ref{eq:v_l2_convergence}) and
(\ref{eq:forward_prediction_bound}) yields
\[
    \mathbb{E}\!\left[
        \operatorname{Var}(V_{\sigma}\mid U)
    \right]
    \longrightarrow
    0.
\]
Suppressing the explicit dependence of $V$ on $\sigma$, as in the main text,
gives Eq.~(\ref{eq:vanishing_forward_uncertainty}) and completes the proof.
\hfill$\square$

\subsection{Proof of Theorem~\ref{thm:latent_identifiability}}

\noindent\textit{Proof.}
For clarity, we make the dependence on the noise scale explicit. Let
\[
    Z_{2,\sigma}
    =
    f(Z_1)+\sigma\varepsilon,
\]
and denote its cumulative distribution function by $F_{Z_{2,\sigma}}$.
Define
\[
    V_{\sigma}
    =
    F_{Z_{2,\sigma}}(Z_{2,\sigma}),
\]
while
\[
    U
    =
    F_{Z_1}(Z_1).
\]
Since $Z_1$ and $Z_{2,\sigma}$ are continuous, the probability integral
transforms $U$ and $V_{\sigma}$ are uniformly distributed on $[0,1]$.
Therefore,
\[
    \operatorname{Var}(U)
    =
    \operatorname{Var}(V_{\sigma})
    =
    \frac{1}{12}.
\]

By the law of total variance applied to $V_{\sigma}$ conditional on $U$,
we have
\begin{align}
    \operatorname{Var}(V_{\sigma})
    &=
    \operatorname{Var}\!\left(
        \mathbb{E}[V_{\sigma}\mid U]
    \right)
    +
    \mathbb{E}\!\left[
        \operatorname{Var}(V_{\sigma}\mid U)
    \right].
    \label{eq:thm3_forward_total_variance}
\end{align}
Using $\operatorname{Var}(V_{\sigma})=1/12$, the forward directional
dependence can be equivalently written as
\begin{align}
    \rho_{Z_1\rightarrow Z_2}^{2}
    &=
    12\operatorname{Var}\!\left(
        \mathbb{E}[V_{\sigma}\mid U]
    \right) \nonumber\\
    &=
    1
    -
    12\mathbb{E}\!\left[
        \operatorname{Var}(V_{\sigma}\mid U)
    \right].
    \label{eq:thm3_forward_residual_form}
\end{align}

Similarly, applying the law of total variance to $U$ conditional on
$V_{\sigma}$ yields
\begin{align}
    \rho_{Z_2\rightarrow Z_1}^{2}
    &=
    12\operatorname{Var}\!\left(
        \mathbb{E}[U\mid V_{\sigma}]
    \right) \nonumber\\
    &=
    1
    -
    12\mathbb{E}\!\left[
        \operatorname{Var}(U\mid V_{\sigma})
    \right].
    \label{eq:thm3_reverse_residual_form}
\end{align}

Subtracting Eq.~\eqref{eq:thm3_reverse_residual_form} from
Eq.~\eqref{eq:thm3_forward_residual_form}, we obtain
\begin{align}
    \rho_{Z_1\rightarrow Z_2}^{2}
    -
    \rho_{Z_2\rightarrow Z_1}^{2}
    =
    12\Bigl(
        \mathbb{E}\!\left[
            \operatorname{Var}(U\mid V_{\sigma})
        \right]
        -
        \mathbb{E}\!\left[
            \operatorname{Var}(V_{\sigma}\mid U)
        \right]
    \Bigr).
    \label{eq:directional_difference}
\end{align}

By Lemma~\ref{lem:reverse_bound}, the anti-causal conditional uncertainty
is uniformly bounded away from zero for every $\sigma>0$:
\begin{equation}
    \mathbb{E}\!\left[
        \operatorname{Var}(U\mid V_{\sigma})
    \right]
    \ge
    C_f
    >
    0,
    \qquad
    \text{for every }\sigma>0.
    \label{eq:thm3_reverse_lower_bound}
\end{equation}
Importantly, the constant $C_f$ depends only on the structural function
$f$ and the distribution of $Z_1$, and is independent of the noise scale
$\sigma$.

On the other hand, Lemma~\ref{lem:forward_uncertainty} establishes that
\begin{equation}
    \mathbb{E}\!\left[
        \operatorname{Var}(V_{\sigma}\mid U)
    \right]
    \longrightarrow
    0
    \qquad
    \text{as }\sigma\longrightarrow0.
    \label{eq:thm3_forward_convergence}
\end{equation}
Taking $C_f/2>0$, the convergence in
Eq.~\eqref{eq:thm3_forward_convergence} implies that there exists a
threshold $\sigma_0>0$ such that, for every $0<\sigma<\sigma_0$,
\begin{equation}
    \mathbb{E}\!\left[
        \operatorname{Var}(V_{\sigma}\mid U)
    \right]
    <
    \frac{C_f}{2}.
    \label{eq:thm3_sigma_threshold}
\end{equation}

Combining Eqs.~\eqref{eq:thm3_reverse_lower_bound} and
\eqref{eq:thm3_sigma_threshold}, for every $0<\sigma<\sigma_0$ we have
\begin{align}
    \mathbb{E}\!\left[
        \operatorname{Var}(U\mid V_{\sigma})
    \right]
    -
    \mathbb{E}\!\left[
        \operatorname{Var}(V_{\sigma}\mid U)
    \right]
    &>
    C_f-\frac{C_f}{2} \nonumber\\
    &=
    \frac{C_f}{2}
    >
    0.
    \label{eq:thm3_positive_uncertainty_gap}
\end{align}
Substituting this inequality into Eq.~\eqref{eq:directional_difference}
gives
\begin{align}
    \rho_{Z_1\rightarrow Z_2}^{2}
    -
    \rho_{Z_2\rightarrow Z_1}^{2}
    &>
    12\cdot\frac{C_f}{2} \nonumber\\
    &=
    6C_f
    >
    0.
\end{align}
Consequently,
\[
    \rho_{Z_1\rightarrow Z_2}^{2}
    >
    \rho_{Z_2\rightarrow Z_1}^{2}
\]
for every $0<\sigma<\sigma_0$. Suppressing the explicit dependence of
$V_{\sigma}$ on $\sigma$, as in the main text, proves
Eq.~\eqref{eq:latent_identifiability} and completes the proof.
\hfill$\square$

\subsection{Proof of Theorem~\ref{thm:observational_identifiability}}

\noindent\textit{Proof.}
Let
\[
    R_1 = F_{X_1}(X_1),
    \qquad
    R_2 = F_{X_2}(X_2)
\]
denote the PIT ranks of the observed proxy variables. We first show that
each observed rank agrees with its corresponding latent rank up to a
possible reflection.

Because $g_1$ is strictly monotone and continuous, it is invertible on its
range. If $g_1$ is strictly increasing, then
\begin{align}
    R_1
    &=
    F_{X_1}(X_1) \nonumber\\
    &=
   \mathbb{P}\!\left(
    g_1(Z_1') \le g_1(Z_1)\mid Z_1
    \right) \nonumber\\
    &=
   \mathbb{P}(Z_1' \le Z_1\mid Z_1) \nonumber\\
    &=
    F_{Z_1}(Z_1)
    =
    U,
\end{align}
where $Z_1'$ denotes an independent copy of $Z_1$. If $g_1$ is strictly
decreasing, then, using the continuity of $Z_1$,
\begin{align}
    R_1
    &=
    \mathbb{P}\!\left(
        g_1(Z_1') \le g_1(Z_1)\mid Z_1
    \right) \nonumber\\
    &=
    \mathbb{P}(Z_1' \ge Z_1\mid Z_1) \nonumber\\
    &=
    1-F_{Z_1}(Z_1) \nonumber\\
    &=
    1-U
\end{align}
almost surely. Therefore,
\begin{equation}
    R_1
    =
    \begin{cases}
        U, & \text{if $g_1$ is strictly increasing},\\
        1-U, & \text{if $g_1$ is strictly decreasing}.
    \end{cases}
    \label{eq:theorem4_rank_relation_1}
\end{equation}
Analogously,
\begin{equation}
    R_2
    =
    \begin{cases}
        V, & \text{if $g_2$ is strictly increasing},\\
        1-V, & \text{if $g_2$ is strictly decreasing}.
    \end{cases}
    \label{eq:theorem4_rank_relation_2}
\end{equation}

Equivalently, there exist constants
$a_1,a_2\in\{0,1\}$ and $b_1,b_2\in\{-1,1\}$ such that
\[
    R_1=a_1+b_1U,
    \qquad
    R_2=a_2+b_2V.
\]
Because these transformations are bijective,
\[
    \sigma(R_1)=\sigma(U),
    \qquad
    \sigma(R_2)=\sigma(V).
\]
Consequently,
\begin{align}
    \mathbb{E}[R_2\mid R_1]
    &=
    a_2+b_2\mathbb{E}[V\mid U],
\end{align}
and hence
\begin{align}
    \operatorname{Var}\!\left(
        \mathbb{E}[R_2\mid R_1]
    \right)
    &=
    \operatorname{Var}\!\left(
        \mathbb{E}[V\mid U]
    \right).
    \label{eq:theorem4_forward_invariance}
\end{align}
Similarly,
\begin{align}
    \operatorname{Var}\!\left(
        \mathbb{E}[R_1\mid R_2]
    \right)
    &=
    \operatorname{Var}\!\left(
        \mathbb{E}[U\mid V]
    \right).
    \label{eq:theorem4_reverse_invariance}
\end{align}

It follows from Definition~\ref{def:dd} that
\begin{align}
    \rho_{X_1\rightarrow X_2}^{2}
    &=
    12\operatorname{Var}\!\left(
        \mathbb{E}[R_2\mid R_1]
    \right) \nonumber\\
    &=
    12\operatorname{Var}\!\left(
        \mathbb{E}[V\mid U]
    \right) \nonumber\\
    &=
    \rho_{Z_1\rightarrow Z_2}^{2},
    \label{eq:theorem4_forward_equivalence}
\end{align}
and
\begin{align}
    \rho_{X_2\rightarrow X_1}^{2}
    &=
    12\operatorname{Var}\!\left(
        \mathbb{E}[R_1\mid R_2]
    \right) \nonumber\\
    &=
    12\operatorname{Var}\!\left(
        \mathbb{E}[U\mid V]
    \right) \nonumber\\
    &=
    \rho_{Z_2\rightarrow Z_1}^{2}.
    \label{eq:theorem4_reverse_equivalence}
\end{align}

For every $0<\sigma<\sigma_0$, Theorem~\ref{thm:latent_identifiability}
gives
\[
    \rho_{Z_1\rightarrow Z_2}^{2}
    >
    \rho_{Z_2\rightarrow Z_1}^{2}.
\]
Combining this inequality with
Eqs.~\eqref{eq:theorem4_forward_equivalence} and
\eqref{eq:theorem4_reverse_equivalence} yields
\[
    \rho_{X_1\rightarrow X_2}^{2}
    >
    \rho_{X_2\rightarrow X_1}^{2}.
\]
Thus, continuous strictly monotone measurement mappings preserve the
directional dependence ordering, regardless of whether they are increasing
or decreasing. This proves Eq.~\eqref{eq:observational_inequality}.
\hfill$\square$

\subsection{Proof of Corollary~\ref{cor:mixed_asymptotic}}
In the mixed setting, the observed directional dependence measures are
understood through the category-wise latent-rank surrogate
$\widetilde V_k=\mathbb{E}[V\mid X_2^{(k)}]$, consistently with the
observable components defined in Eqs.~\eqref{eq:decomposition_21} and
\eqref{eq:decomposition_12}.

\noindent\textit{Proof.}
To make the dependence on the number of categories explicit, let
$X_2^{(k)}$ denote the $k$-category ordinal observation of $Z_2$. Define
\[
    V=F_{Z_2}(Z_2),
\]
and let
\[
    0=q_0^{(k)}
    <
    q_1^{(k)}
    <
    \cdots
    <
    q_k^{(k)}=1
\]
be the corresponding category boundaries in the PIT space. Thus,
\begin{equation}
    X_2^{(k)}=j
    \quad\Longleftrightarrow\quad
    q_j^{(k)}
    \le V
    <
    q_{j+1}^{(k)},
    \qquad
    j=0,\ldots,k-1.
    \label{eq:cor1_rank_partition}
\end{equation}
Since $V\sim\operatorname{Unif}[0,1]$, the category probabilities satisfy
\begin{equation}
    p_j^{(k)}
    =
    \mathbb{P}(X_2^{(k)}=j)
    =
    q_{j+1}^{(k)}-q_j^{(k)}.
    \label{eq:cor1_category_probability}
\end{equation}

Let
\[
    \widetilde V_k
    =
    \mathbb{E}[V\mid X_2^{(k)}]
\]
be the category-wise conditional mean of the latent effect rank. From
Eq.~\eqref{eq:cor1_rank_partition},
\[
    V\mid X_2^{(k)}=j
    \sim
    \operatorname{Unif}
    \left[
        q_j^{(k)},q_{j+1}^{(k)}
    \right),
\]
and therefore
\begin{equation}
    \widetilde V_k
    =
    \frac{
        q_j^{(k)}+q_{j+1}^{(k)}
    }{2}
    \qquad
    \text{on the event }X_2^{(k)}=j.
    \label{eq:cor1_category_midpoint}
\end{equation}

We first establish that $\widetilde V_k$ converges to $V$ in mean square.
Using the conditional variance of a uniform random variable,
\begin{align}
    \mathbb{E}\!\left[
        (V-\widetilde V_k)^2
    \right]
    &=
    \mathbb{E}\!\left[
        \operatorname{Var}
        (V\mid X_2^{(k)})
    \right] \nonumber\\
    &=
    \sum_{j=0}^{k-1}
    p_j^{(k)}
    \frac{(p_j^{(k)})^2}{12} \nonumber\\
    &=
    \frac{1}{12}
    \sum_{j=0}^{k-1}
    (p_j^{(k)})^3.
    \label{eq:cor1_midpoint_error_exact}
\end{align}
Furthermore,
\begin{align}
    \sum_{j=0}^{k-1}
    (p_j^{(k)})^3
    &\le
    \left(
        \max_{0\le j\le k-1}p_j^{(k)}
    \right)^2
    \sum_{j=0}^{k-1}p_j^{(k)} \nonumber\\
    &=
    \left(
        \max_{0\le j\le k-1}p_j^{(k)}
    \right)^2.
\end{align}
Hence,
\begin{equation}
    \mathbb{E}\!\left[
        (V-\widetilde V_k)^2
    \right]
    \le
    \frac{1}{12}
    \left(
        \max_{0\le j\le k-1}p_j^{(k)}
    \right)^2
    \longrightarrow
    0.
    \label{eq:cor1_midpoint_l2}
\end{equation}
Therefore,
\[
    \widetilde V_k
    \longrightarrow
    V
    \qquad\text{in }L^2.
\]

Let
\[
    R=F_{X_1}(X_1)
\]
denote the observable PIT rank of the continuous proxy. As shown in the
proof of Theorem~\ref{thm:observational_identifiability},
\[
    R=U
    \quad\text{or}\quad
    R=1-U,
\]
depending on whether $g_1$ is increasing or decreasing. In either case,
\[
    \sigma(R)=\sigma(U).
\]

For the forward direction, the observable mixed directional score is
\begin{equation}
    \rho_{X_1\rightarrow X_2^{(k)}}^{2}
    =
    12\operatorname{Var}\!\left(
        \mathbb{E}[\widetilde V_k\mid R]
    \right).
    \label{eq:cor1_forward_mixed_score}
\end{equation}
By the contraction property of conditional expectation in $L^2$,
\begin{align}
    \left\|
        \mathbb{E}[\widetilde V_k\mid R]
        -
        \mathbb{E}[V\mid R]
    \right\|_2
    &=
    \left\|
        \mathbb{E}[\widetilde V_k-V\mid R]
    \right\|_2 \nonumber\\
    &\le
    \|\widetilde V_k-V\|_2
    \longrightarrow
    0.
    \label{eq:cor1_forward_conditional_l2}
\end{align}
Since all the involved conditional expectations take values in $[0,1]$,
$L^2$ convergence implies convergence of their first and second moments.
Consequently,
\begin{equation}
    \operatorname{Var}\!\left(
        \mathbb{E}[\widetilde V_k\mid R]
    \right)
    \longrightarrow
    \operatorname{Var}\!\left(
        \mathbb{E}[V\mid R]
    \right).
    \label{eq:cor1_forward_variance_convergence}
\end{equation}
Because $\sigma(R)=\sigma(U)$,
\[
    \operatorname{Var}\!\left(
        \mathbb{E}[V\mid R]
    \right)
    =
    \operatorname{Var}\!\left(
        \mathbb{E}[V\mid U]
    \right).
\]
It follows that
\begin{equation}
    \lim_{k\rightarrow\infty}
    \rho_{X_1\rightarrow X_2^{(k)}}^{2}
    =
    12\operatorname{Var}\!\left(
        \mathbb{E}[V\mid U]
    \right)
    =
    \rho_{Z_1\rightarrow Z_2}^{2}.
    \label{eq:cor1_forward_limit}
\end{equation}

We next consider the reverse direction. Let
\[
    m_R(V)
    =
    \mathbb{E}[R\mid V]
\]
denote a measurable version of the reverse regression function. Since
$X_2^{(k)}$ is a deterministic function of $V$, the tower property gives
\begin{align}
    \mathbb{E}[R\mid X_2^{(k)}]
    &=
    \mathbb{E}\!\left[
        \mathbb{E}[R\mid V]
        \mid X_2^{(k)}
    \right] \nonumber\\
    &=
    \mathbb{E}\!\left[
        m_R(V)\mid X_2^{(k)}
    \right].
    \label{eq:cor1_reverse_projection}
\end{align}

For each $k$, let $\mathcal{P}_k$ denote the partition of $[0,1]$ formed
by the intervals
\[
    I_j^{(k)}
    =
    [q_j^{(k)},q_{j+1}^{(k)}),
    \qquad
    j=0,\ldots,k-1.
\]
Its mesh size is
\[
    |\mathcal{P}_k|
    =
    \max_j |I_j^{(k)}|
    =
    \max_j p_j^{(k)}
    \longrightarrow
    0.
\]

We now show that the interval-wise conditional expectation of $m_R(V)$
converges to $m_R(V)$ in $L^2$. Since $m_R\in L^2([0,1])$, for any
$\eta>0$, there exists a continuous function $h$ on $[0,1]$ such that
\[
    \|m_R-h\|_2<\eta.
\]
Let
\[
    P_k\phi
    =
    \mathbb{E}[\phi(V)\mid X_2^{(k)}]
\]
denote the interval-wise averaging operator associated with
$\mathcal{P}_k$. Since conditional expectation is an $L^2$ contraction,
\begin{align}
    \|P_km_R-m_R\|_2
    &\le
    \|P_k(m_R-h)\|_2
    +
    \|P_kh-h\|_2
    +
    \|h-m_R\|_2 \nonumber\\
    &\le
    2\|m_R-h\|_2
    +
    \|P_kh-h\|_2 \nonumber\\
    &<
    2\eta+\|P_kh-h\|_2.
    \label{eq:cor1_projection_bound}
\end{align}
Because $h$ is uniformly continuous on $[0,1]$ and
$|\mathcal{P}_k|\to0$, its interval averages converge uniformly to $h$.
Thus,
\[
    \|P_kh-h\|_2
    \longrightarrow
    0.
\]
Since $\eta>0$ is arbitrary, Eq.~\eqref{eq:cor1_projection_bound} implies
\begin{equation}
    \left\|
        \mathbb{E}[m_R(V)\mid X_2^{(k)}]
        -
        m_R(V)
    \right\|_2
    \longrightarrow
    0.
    \label{eq:cor1_reverse_l2_convergence}
\end{equation}
Combining Eqs.~\eqref{eq:cor1_reverse_projection} and
\eqref{eq:cor1_reverse_l2_convergence}, we obtain
\[
    \mathbb{E}[R\mid X_2^{(k)}]
    \longrightarrow
    \mathbb{E}[R\mid V]
    \qquad\text{in }L^2.
\]
Therefore,
\begin{equation}
    \operatorname{Var}\!\left(
        \mathbb{E}[R\mid X_2^{(k)}]
    \right)
    \longrightarrow
    \operatorname{Var}\!\left(
        \mathbb{E}[R\mid V]
    \right).
    \label{eq:cor1_reverse_variance_convergence}
\end{equation}

If $R=U$, then
\[
    \operatorname{Var}\!\left(
        \mathbb{E}[R\mid V]
    \right)
    =
    \operatorname{Var}\!\left(
        \mathbb{E}[U\mid V]
    \right).
\]
If $R=1-U$, then
\[
    \mathbb{E}[R\mid V]
    =
    1-\mathbb{E}[U\mid V],
\]
and the same variance equality still holds. Consequently,
\begin{equation}
    \lim_{k\rightarrow\infty}
    \rho_{X_2^{(k)}\rightarrow X_1}^{2}
    =
    12\operatorname{Var}\!\left(
        \mathbb{E}[U\mid V]
    \right)
    =
    \rho_{Z_2\rightarrow Z_1}^{2}.
    \label{eq:cor1_reverse_limit}
\end{equation}

Finally, for every $0<\sigma<\sigma_0$,
Theorem~\ref{thm:latent_identifiability} gives
\[
    \rho_{Z_1\rightarrow Z_2}^{2}
    >
    \rho_{Z_2\rightarrow Z_1}^{2}.
\]
Using Eqs.~\eqref{eq:cor1_forward_limit} and
\eqref{eq:cor1_reverse_limit}, we conclude that
\[
    \lim_{k\rightarrow\infty}
    \rho_{X_1\rightarrow X_2^{(k)}}^{2}
    >
    \lim_{k\rightarrow\infty}
    \rho_{X_2^{(k)}\rightarrow X_1}^{2}.
\]
Suppressing the superscript $(k)$ on $X_2$, as in the main text, gives
Eq.~\eqref{eq:mixed_asymptotic_inequality} and completes the proof.
\hfill$\square$

\subsection{Proof of the latent-to-observed decompositions}

Here, we derive Eqs.~\eqref{eq:decomposition_21} and
\eqref{eq:decomposition_12} in the subsection on latent-to-observed decompositions. Let
\[
    U=F_{Z_1}(Z_1),
    \qquad
    V=F_{Z_2}(Z_2),
\]
and let
\[
    R=F_{X_1}(X_1)
\]
denote the observable PIT rank of the continuous proxy. Since $g_1$ is
strictly monotone, Theorem~\ref{thm:observational_identifiability} implies
that
\[
    R=U
    \quad\text{or}\quad
    R=1-U.
\]
In either case,
\[
    \sigma(R)=\sigma(U),
\]
and affine reflection does not change the variance of a conditional
expectation.

\paragraph{Reverse direction.}
Define the reverse regression function
\[
    m(V)
    =
    \mathbb{E}[U\mid V].
\]
Because $X_2$ is a deterministic function of $V$, the tower property gives
\begin{align}
    \mathbb{E}[m(V)\mid X_2]
    &=
    \mathbb{E}\!\left[
        \mathbb{E}[U\mid V]
        \mid X_2
    \right] \nonumber\\
    &=
    \mathbb{E}[U\mid X_2].
    \label{eq:reverse_decomposition_tower}
\end{align}
Applying the law of total variance to the random variable $m(V)$
conditional on $X_2$, we obtain
\begin{align}
    \operatorname{Var}(m(V))
    &=
    \operatorname{Var}\!\left(
        \mathbb{E}[m(V)\mid X_2]
    \right)
    +
    \mathbb{E}\!\left[
        \operatorname{Var}(m(V)\mid X_2)
    \right] \nonumber\\
    &=
    \operatorname{Var}\!\left(
        \mathbb{E}[U\mid X_2]
    \right)
    +
    \mathbb{E}\!\left[
        \operatorname{Var}\!\left(
            \mathbb{E}[U\mid V]\mid X_2
        \right)
    \right].
    \label{eq:reverse_decomposition_variance}
\end{align}

If $R=U$, then
\[
    \operatorname{Var}\!\left(
        \mathbb{E}[R\mid X_2]
    \right)
    =
    \operatorname{Var}\!\left(
        \mathbb{E}[U\mid X_2]
    \right).
\]
If $R=1-U$, then
\[
    \mathbb{E}[R\mid X_2]
    =
    1-\mathbb{E}[U\mid X_2],
\]
and the same variance equality remains valid. Therefore,
\begin{equation}
    \operatorname{Var}\!\left(
        \mathbb{E}[R\mid X_2]
    \right)
    =
    \operatorname{Var}\!\left(
        \mathbb{E}[U\mid X_2]
    \right).
    \label{eq:reverse_rank_reflection}
\end{equation}

Multiplying Eq.~\eqref{eq:reverse_decomposition_variance} by $12$ and
using
\[
    \rho_{Z_2\rightarrow Z_1}^{2}
    =
    12\operatorname{Var}\!\left(
        \mathbb{E}[U\mid V]
    \right)
\]
yields
\begin{align}
    \rho_{Z_2\rightarrow Z_1}^{2}
    &=
    12\operatorname{Var}\!\left(
        \mathbb{E}[R\mid X_2]
    \right) \nonumber\\
    &\quad+
    12\mathbb{E}\!\left[
        \operatorname{Var}\!\left(
            \mathbb{E}[U\mid V]\mid X_2
        \right)
    \right],
\end{align}
which proves Eq.~\eqref{eq:decomposition_21}.

\paragraph{Forward direction.}
Let
\[
    \widetilde V
    =
    \mathbb{E}[V\mid X_2]
\]
be the category-wise latent-rank surrogate. By adding and subtracting
$12\operatorname{Var}(\mathbb{E}[\widetilde V\mid U])$, we obtain
\begin{align}
    \rho_{Z_1\rightarrow Z_2}^{2}
    &=
    12\operatorname{Var}\!\left(
        \mathbb{E}[V\mid U]
    \right) \nonumber\\
    &=
    12\operatorname{Var}\!\left(
        \mathbb{E}[\widetilde V\mid U]
    \right) \nonumber\\
    &\quad+
    12\Bigl\{
        \operatorname{Var}\!\left(
            \mathbb{E}[V\mid U]
        \right)
        -
        \operatorname{Var}\!\left(
            \mathbb{E}[\widetilde V\mid U]
        \right)
    \Bigr\}.
    \label{eq:forward_add_subtract}
\end{align}

Since $\sigma(R)=\sigma(U)$, conditioning on $R$ is equivalent to
conditioning on $U$. Hence,
\begin{equation}
    \mathbb{E}[\widetilde V\mid R]
    =
    \mathbb{E}[\widetilde V\mid U]
    \qquad\text{almost surely},
    \label{eq:forward_same_sigma_field}
\end{equation}
where the equality is understood as equality of versions measurable with
respect to the same sigma-algebra. Consequently,
\[
    \operatorname{Var}\!\left(
        \mathbb{E}[\widetilde V\mid R]
    \right)
    =
    \operatorname{Var}\!\left(
        \mathbb{E}[\widetilde V\mid U]
    \right).
\]
Substituting this equality into
Eq.~\eqref{eq:forward_add_subtract} gives
\begin{align}
    \rho_{Z_1\rightarrow Z_2}^{2}
    &=
    12\operatorname{Var}\!\left(
        \mathbb{E}[\widetilde V\mid R]
    \right) \nonumber\\
    &\quad+
    12\Bigl\{
        \operatorname{Var}\!\left(
            \mathbb{E}[V\mid U]
        \right)
        -
        \operatorname{Var}\!\left(
            \mathbb{E}[\widetilde V\mid U]
        \right)
    \Bigr\},
\end{align}
which proves Eq.~\eqref{eq:decomposition_12}.
\hfill$\square$

\subsection{Proof of the forward observable bound}
We here prove the forward observable bound in Eq.\eqref{eq:forward_observable_bound} in the subsection on interval-based correction terms.

\noindent\textit{Proof.}
Recall that
\[
    \widetilde V
    =
    \mathbb{E}[V\mid X_2].
\]
Since $R$ and $U$ generate the same sigma-algebra,
\[
    D_{X_1\rightarrow X_2}
    =
    12\operatorname{Var}\!\left(
        \mathbb{E}[\widetilde V\mid U]
    \right).
\]
Moreover,
\[
    \rho_{Z_1\rightarrow Z_2}^{2}
    =
    12\operatorname{Var}\!\left(
        \mathbb{E}[V\mid U]
    \right).
\]

By the tower property,
\[
    \mathbb{E}[\widetilde V]
    =
    \mathbb{E}\!\left[
        \mathbb{E}[V\mid X_2]
    \right]
    =
    \mathbb{E}[V]
    =
    \frac{1}{2}.
\]
Define the centered conditional regressions
\[
    A
    =
    \mathbb{E}[V\mid U]-\frac{1}{2},
    \qquad
    B
    =
    \mathbb{E}[\widetilde V\mid U]-\frac{1}{2}.
\]
Then
\begin{align}
    \sqrt{\rho_{Z_1\rightarrow Z_2}^{2}}
    &=
    \sqrt{12}\,\|A\|_2,
    \label{eq:rho_as_l2_norm}\\
    \sqrt{D_{X_1\rightarrow X_2}}
    &=
    \sqrt{12}\,\|B\|_2.
    \label{eq:d_as_l2_norm}
\end{align}

Using the reverse triangle inequality in $L^2$,
\begin{align}
    \left|
        \sqrt{\rho_{Z_1\rightarrow Z_2}^{2}}
        -
        \sqrt{D_{X_1\rightarrow X_2}}
    \right|
    &=
    \sqrt{12}
    \left|
        \|A\|_2-\|B\|_2
    \right| \nonumber\\
    &\le
    \sqrt{12}\,
    \|A-B\|_2.
    \label{eq:reverse_triangle_dd}
\end{align}
Furthermore,
\begin{align}
    A-B
    &=
    \mathbb{E}[V\mid U]
    -
    \mathbb{E}[\widetilde V\mid U] \nonumber\\
    &=
    \mathbb{E}[V-\widetilde V\mid U].
\end{align}
Since conditional expectation is a contraction in $L^2$,
\begin{align}
    \|A-B\|_2
    &=
    \left\|
        \mathbb{E}[V-\widetilde V\mid U]
    \right\|_2 \nonumber\\
    &\le
    \|V-\widetilde V\|_2.
    \label{eq:conditional_expectation_contraction}
\end{align}

For category $X_2=j$, the latent PIT rank satisfies
\[
    V\mid X_2=j
    \sim
    \operatorname{Unif}[q_j,q_{j+1}),
\]
where
\[
    p_j=q_{j+1}-q_j.
\]
Therefore,
\[
    \operatorname{Var}(V\mid X_2=j)
    =
    \frac{p_j^2}{12}.
\]
Because $\widetilde V=\mathbb{E}[V\mid X_2]$, we have
\begin{align}
    \|V-\widetilde V\|_2^2
    &=
    \mathbb{E}\!\left[
        (V-\widetilde V)^2
    \right] \nonumber\\
    &=
    \mathbb{E}\!\left[
        \operatorname{Var}(V\mid X_2)
    \right] \nonumber\\
    &=
    \sum_{j=0}^{k-1}
    p_j\frac{p_j^2}{12} \nonumber\\
    &=
    \frac{1}{12}
    \sum_{j=0}^{k-1}p_j^3.
    \label{eq:within_category_rank_error}
\end{align}
Thus,
\[
    \sqrt{12}\,
    \|V-\widetilde V\|_2
    =
    \left(
        \sum_{j=0}^{k-1}p_j^3
    \right)^{1/2}.
\]
Combining Eqs.~\eqref{eq:reverse_triangle_dd},
\eqref{eq:conditional_expectation_contraction}, and
\eqref{eq:within_category_rank_error}, we obtain
\begin{equation}
    \left|
        \sqrt{\rho_{Z_1\rightarrow Z_2}^{2}}
        -
        \sqrt{D_{X_1\rightarrow X_2}}
    \right|
    \le
    \left(
        \sum_{j=0}^{k-1}p_j^3
    \right)^{1/2}
    =
    r_{X_2}.
\end{equation}
This proves Eq.~\eqref{eq:forward_observable_bound}.
\hfill$\square$

\subsection{Proof of Theorem~\ref{thm:Causal Consistency of Corrected_Scores}}
\label{app:proof_thm5}

\noindent\textit{Proof.}
Fix $k$ and let $(i,j)\in\{(1,2),(2,1)\}$ be such that
$Z_i\rightarrow Z_j$ is the true causal direction.
Throughout the proof, $X_1$ is the continuous proxy and
$X_2$ is the ordinal proxy, regardless of the causal direction.

Let $U_a=F_{Z_a}(Z_a)$ for $a\in\{1,2\}$, with the dependence
on $\sigma$ suppressed. Applying
Eq.~\eqref{eq:directional_difference}
with $Z_i$ as the cause and $Z_j$ as the effect gives
\[
\begin{aligned}
G_Z(\sigma)
&:=
\rho^2_{Z_i\rightarrow Z_j}
-
\rho^2_{Z_j\rightarrow Z_i}
\\
&=
12\Bigl(
    \mathbb{E}[\operatorname{Var}(U_i\mid U_j)]
    -
    \mathbb{E}[\operatorname{Var}(U_j\mid U_i)]
\Bigr).
\end{aligned}
\]
Under the assumptions of Lemmas~\ref{lem:reverse_bound}
and~\ref{lem:forward_uncertainty} in the true causal
direction, the first expectation is bounded below by
\[
    C_f
    =
    \mathbb{E}\!\left[
        \operatorname{Var}(U_i\mid f(Z_i))
    \right]
    >0
\]
for every $\sigma>0$, whereas the second tends to zero
as $\sigma\to0$. Hence,
\[
    \liminf_{\sigma\to0}G_Z(\sigma)
    \ge 12C_f.
\]

Let $S_{12}(\sigma)$ and $S_{21}(\sigma)$ be the population
counterparts of the corrected scores in
Eq.~\eqref{eq:corrected_directional_estimates}, given by
\[
\begin{aligned}
S_{12}(\sigma)
&=
\frac{
    L_{X_1\rightarrow X_2}
    +
    U_{X_1\rightarrow X_2}
}{2},
\\
S_{21}(\sigma)
&=
D_{X_2\rightarrow X_1}
+
\frac{
    1-D_{X_2\rightarrow X_1}
}{2k}.
\end{aligned}
\]
By Eq.~\eqref{eq:forward_bounds}, the interval centered at
$S_{12}(\sigma)$ with radius $H(\sigma)$ contains
$\rho^2_{Z_1\rightarrow Z_2}$. Thus,
\[
    E_{X_1\rightarrow X_2}(\sigma)
    \le H(\sigma).
\]
For either causal direction, the triangle inequality gives
\[
\begin{aligned}
G_X(\sigma)
&:=
S_{ij}(\sigma)-S_{ji}(\sigma)
\\
&\ge
G_Z(\sigma)
-
E_{X_1\rightarrow X_2}(\sigma)
-
E_{X_2\rightarrow X_1}(\sigma)
\\
&\ge
G_Z(\sigma)
-
H(\sigma)
-
E_{X_2\rightarrow X_1}(\sigma).
\end{aligned}
\]
Taking the lower limit as $\sigma\downarrow0$
and using the assumed limits yields
\[
\begin{aligned}
\liminf_{\sigma\to0}G_X(\sigma)
&\ge
\liminf_{\sigma\to0}G_Z(\sigma)
-
H(0)
-
E_{X_2\rightarrow X_1}(0)
\\
&\ge
12C_f-H(0)-E_{X_2\rightarrow X_1}(0)
\\
&>0,
\end{aligned}
\]
where the last inequality follows from the margin condition
in Theorem~\ref{thm:Causal Consistency of Corrected_Scores}.
Consequently, there exists $\sigma_k>0$ such that
\[
    G_X(\sigma)>0
\]
for every $0<\sigma<\sigma_k$.
We choose $\sigma_k$ small enough that the assumed
componentwise consistency also holds throughout this interval.

Now fix any $0<\sigma<\sigma_k$.
For fixed $k$, both corrected scores are continuous functions
of the observable components and the category probabilities.
By the assumed consistency of their empirical estimators
and the continuous mapping theorem, we obtain
\[
    \widehat{\rho}^{\,2}_{X_1\rightarrow X_2}
    \xrightarrow{p}
    S_{12}(\sigma),
    \qquad
    \widehat{\rho}^{\,2}_{X_2\rightarrow X_1}
    \xrightarrow{p}
    S_{21}(\sigma).
\]
It follows that
\[
    \widehat G_n(\sigma)
    :=
    \widehat{\rho}^{\,2}_{X_i\rightarrow X_j}
    -
    \widehat{\rho}^{\,2}_{X_j\rightarrow X_i}
    \xrightarrow{p}
    G_X(\sigma)
    \qquad\text{as }n\to\infty.
\]
Since $G_X(\sigma)>0$, we have
\[
\begin{aligned}
\mathbb{P}\!\left(
    \widehat G_n(\sigma)\le 0
\right)
&\le
\mathbb{P}\!\left(
    \left|
        \widehat G_n(\sigma)-G_X(\sigma)
    \right|
    \ge G_X(\sigma)
\right)
\\
&\longrightarrow 0.
\end{aligned}
\]
Taking complements, we conclude that
\[
    \lim_{n\rightarrow\infty}
    \mathbb{P}\!\left(
        \widehat{\rho}^{\,2}_{X_i\rightarrow X_j}
        >
        \widehat{\rho}^{\,2}_{X_j\rightarrow X_i}
    \right)
    =1.
\]
This establishes
Eq.~\eqref{eq:corrected_direction_consistency}
and completes the proof.
\hfill$\square$

\section{Algorithmic Details}
\label{app:algorithmic_details}

This section provides additional implementation details for
Algorithms~\ref{alg:proposed_method} and~\ref{alg:cocalm}. The complete
procedure consists of three stages: modality determination, directional
score estimation, and causal direction selection.

\subsection{Modality determination}

When the data types are known in advance
($\mathtt{mixed}=\texttt{true}$), the continuous variable and the ordinal
variable are directly assigned to $\mathrm{Cont}$ and $\mathrm{Ord}$,
respectively. If their original order is reversed, the variables are
internally reordered before applying \textsc{COCALM}. The estimated
directional scores are subsequently mapped back to the original ordering
of $(X_1,X_2)$.

When the data types are unknown
($\mathtt{mixed}=\texttt{false}$), we calculate the relative continuity
score
\[
    \widehat C(X_s)
    =
    \frac{\widehat H(X_s)}{\log n},
    \qquad
    s\in\{1,2\},
\]

\[
    \widehat H(X_s)
    =
    -\sum_{r=1}^{m_s}
    \widehat p_{sr}\log \widehat p_{sr},
\]
where $m_s$ is the number of distinct values of $X_s$, and
$\widehat p_{sr}$ is the empirical probability of its $r$-th distinct
value.

If both variables satisfy
\[
    \min\{
        \widehat C(X_1),
        \widehat C(X_2)
    \}
    >
    \delta,
\]
they are processed using the continuous--continuous branch. Otherwise,
the variable with the larger continuity score is assigned as
$\mathrm{Cont}$, while the other variable is assigned as $\mathrm{Ord}$:
\begin{equation}
(\mathrm{Cont},\mathrm{Ord})
=
\begin{cases}
(X_1,X_2),
&
\widehat C(X_1)\ge \widehat C(X_2),
\\[1mm]
(X_2,X_1),
&
\widehat C(X_2)>\widehat C(X_1).
\end{cases}
\label{eq:automatic_modality_assignment}
\end{equation}
After applying \textsc{COCALM}, the returned scores are restored to the
original ordering of $(X_1,X_2)$.

The threshold $\delta$ controls the distinction between approximately
continuous and coarsened variables. We use $\delta=0.5$ in the reported
experiments according to the sensitivity analysis in
Figure~\ref{fig:combined_results}(b).

\subsection{Continuous--continuous estimation}
\label{app:continuous_continuous_estimation}

For two continuous variables, each observation is first transformed into
its normalized empirical rank:
\[
    \widehat R_i^{X_s}
    =
    \frac{
        \operatorname{rank}(x_{s,i})-\frac{1}{2}
    }{n},
    \qquad
    s\in\{1,2\}.
\]
Average ranks are used when numerical ties occur. Under the continuous
measurement model, population-level ties occur with probability zero;
thus, this treatment is mainly required for finite-precision
observations.

Let
\[
    m_{2\mid1}(r)
    =
    \mathbb{E}
    \left[
        R^{X_2}\mid R^{X_1}=r
    \right]
\]
denote the forward rank-regression function. We estimate
$m_{2\mid1}$ using a nonparametric regression procedure applied in the
rank space. Let $\widehat m_{2\mid1}$ denote the resulting estimator.
The forward directional dependence is estimated by
\begin{equation}
    \widehat\rho_{X_1\rightarrow X_2}^{\,2}
    =
    12\cdot
    \frac{1}{n}
    \sum_{i=1}^{n}
    \left\{
        \widehat m_{2\mid1}
        \left(
            \widehat R_i^{X_1}
        \right)
        -
        \overline{\widehat m}_{2\mid1}
    \right\}^{2},
    \label{eq:appendix_continuous_forward_score}
\end{equation}
where
\[
    \overline{\widehat m}_{2\mid1}
    =
    \frac{1}{n}
    \sum_{i=1}^{n}
    \widehat m_{2\mid1}
    \left(
        \widehat R_i^{X_1}
    \right).
\]

The reverse directional score
$\widehat\rho_{X_2\rightarrow X_1}^{\,2}$ is obtained analogously by
estimating
\[
    m_{1\mid2}(r)
    =
    \mathbb{E}
    \left[
        R^{X_1}\mid R^{X_2}=r
    \right].
\]
To ensure a symmetric comparison, the same regression family and
hyperparameter-selection procedure are used in both directions. The
direction associated with the larger estimated directional dependence
is returned. A numerical tie is treated as no decision.
\subsection{Continuous--ordinal estimation}

Suppose $X_1$ is continuous and $X_2$ is ordinal with $k$ ordered
categories. The \textsc{COCALM} branch proceeds through the following
five steps.

\paragraph{Step 1: Continuous rank construction.}
The normalized empirical rank of the continuous variable is computed as
\[
    \widehat R_i
    =
    \frac{
        \operatorname{rank}(x_{1,i})-\frac{1}{2}
    }{n},
    \qquad
    i=1,\ldots,n.
\]

\paragraph{Step 2: Ordinal rank-surrogate construction.}
For each ordinal category $j$, we calculate its empirical probability:
\[
    \widehat p_j
    =
    \frac{1}{n}
    \sum_{i=1}^{n}
    \mathbb{I}(x_{2,i}=j),
    \qquad
    j=0,\ldots,k-1.
\]
The corresponding cumulative probability boundaries are
\[
    \widehat q_j
    =
    \sum_{\ell=0}^{j-1}\widehat p_\ell,
    \qquad
    \widehat q_0=0,
    \qquad
    \widehat q_k=1.
\]
The category-level latent-rank surrogate is then defined as
\[
    \widehat{\widetilde v}_j
    =
    \frac{
        \widehat q_j+\widehat q_{j+1}
    }{2}.
\]
Each observation with $x_{2,i}=j$ is consequently assigned the surrogate
rank $\widehat{\widetilde v}_j$. An order-preserving relabeling of the
ordinal categories does not affect these quantities. Categories with
zero empirical frequency make no contribution to the directional
scores.

\paragraph{Step 3: Reverse observable component.}
For the ordinal-to-continuous direction, the observations are aggregated
according to their ordinal categories. Let
\[
    \mathcal{I}_j
    =
    \{i:x_{2,i}=j\},
    \qquad
    n_j=|\mathcal{I}_j|.
\]
The category-wise mean continuous rank is
\[
    \overline R_j
    =
    \frac{1}{n_j}
    \sum_{i\in\mathcal{I}_j}\widehat R_i,
\]
and the overall mean is
\[
    \overline R
    =
    \frac{1}{n}
    \sum_{i=1}^{n}\widehat R_i.
\]
The reverse observable component is computed as
\[
    \widehat D_{X_2\rightarrow X_1}
    =
    12
    \sum_{j=0}^{k-1}
    \frac{n_j}{n}
    \left(
        \overline R_j-\overline R
    \right)^2,
\]
which is equivalent to Eq.~\eqref{eq:d_reverse}.

\paragraph{Step 4: Forward observable component.}
For the continuous-to-ordinal direction, the observations are first
sorted according to their continuous empirical ranks $\widehat R_i$ and
then divided into $B_n$ approximately equal-frequency bins. Let
$\mathcal{B}_b$ denote the index set of observations in the $b$-th bin
and let $n_b=|\mathcal{B}_b|$.

For consistency of histogram regression, the number of bins is required
to satisfy
\[
    B_n\rightarrow\infty,
    \qquad
    \frac{B_n}{n}\rightarrow0,
\]
as $n\rightarrow\infty$. The first condition ensures that the partition
becomes increasingly refined, whereas the second condition guarantees
that the average number of observations in each bin diverges. We set
\begin{equation}
    B_n
    =
    \left\lfloor n^{1/3}\right\rfloor.
    \label{eq:number_of_bins}
\end{equation}
This choice satisfies
\[
    B_n\rightarrow\infty,
    \qquad
    \frac{B_n}{n}
    =
    \mathcal{O}(n^{-2/3})
    \rightarrow0,
\]
while the average number of observations per bin is of order
$n/B_n=\mathcal{O}(n^{2/3})$.

Under the standard regularity condition that the conditional mean
function is Lipschitz continuous, the mean-squared error of
one-dimensional histogram regression has the order
\[
    \mathcal{O}
    \left(
        B_n^{-2}
        +
        \frac{B_n}{n}
    \right).
\]
Here, $B_n^{-2}$ represents the squared approximation bias, whereas
$B_n/n$ represents the estimation variance. Balancing the two terms,
\[
    B_n^{-2}
    \asymp
    \frac{B_n}{n},
\]
gives
\[
    B_n^3\asymp n,
    \qquad
    B_n\asymp n^{1/3},
\]
which motivates the choice in Eq.~\eqref{eq:number_of_bins}.

Let
\[
    \overline{\widetilde V}_b
    =
    \frac{1}{n_b}
    \sum_{i\in\mathcal{B}_b}
    \widehat{\widetilde v}_{x_{2,i}}
\]
denote the average ordinal rank surrogate in bin $b$, and let
\[
    \overline{\widetilde V}
    =
    \frac{1}{n}
    \sum_{i=1}^{n}
    \widehat{\widetilde v}_{x_{2,i}}.
\]
The forward observable component is computed as
\[
    \widehat D_{X_1\rightarrow X_2}
    =
    12
    \sum_{b=1}^{B_n}
    \frac{n_b}{n}
    \left(
        \overline{\widetilde V}_b
        -
        \overline{\widetilde V}
    \right)^2,
\]
which is equivalent to Eq.~\eqref{eq:d_forward}. Equal-frequency binning
prevents extremely sparse local groups and provides stable estimation
across different marginal distributions of the continuous proxy.

\paragraph{Step 5: Discretization corrections and direction selection.}
The empirical category probabilities determine the forward uncertainty
radius
\[
    \widehat r_{X_2}
    =
    \left(
        \sum_{j=0}^{k-1}\widehat p_j^3
    \right)^{1/2}.
\]
The empirical lower and upper bounds are
\[
    \widehat L_{X_1\rightarrow X_2}
    =
    \left(
        \max
        \left\{
            0,
            \sqrt{\widehat D_{X_1\rightarrow X_2}}
            -
            \widehat r_{X_2}
        \right\}
    \right)^2
\]
and
\[
    \widehat U_{X_1\rightarrow X_2}
    =
    \left(
        \min
        \left\{
            1,
            \sqrt{\widehat D_{X_1\rightarrow X_2}}
            +
            \widehat r_{X_2}
        \right\}
    \right)^2.
\]
The forward correction is therefore
\[
    \widehat\Delta_{X_1\rightarrow X_2}
    =
    \frac{
        \widehat L_{X_1\rightarrow X_2}
        +
        \widehat U_{X_1\rightarrow X_2}
    }{2}
    -
    \widehat D_{X_1\rightarrow X_2}.
\]
The reverse correction is computed as
\[
    \widehat\Delta_{X_2\rightarrow X_1}
    =
    \frac{
        1-\widehat D_{X_2\rightarrow X_1}
    }{2k}.
\]

The final corrected directional scores are
\[
    \widehat\rho_{X_1\rightarrow X_2}^{\,2}
    =
    \widehat D_{X_1\rightarrow X_2}
    +
    \widehat\Delta_{X_1\rightarrow X_2},
\]
and
\[
    \widehat\rho_{X_2\rightarrow X_1}^{\,2}
    =
    \widehat D_{X_2\rightarrow X_1}
    +
    \widehat\Delta_{X_2\rightarrow X_1}.
\]
The causal direction associated with the larger corrected score is
returned. If the variables were internally reordered during modality
determination, the selected direction is mapped back to the original
variable ordering before being reported.

\subsection{Scope and limitation for ordinal--ordinal data}

The theoretical guarantees of \textsc{COCALM} are established for a
continuous--ordinal pair. In this setting, the continuous proxy preserves
one latent PIT rank up to a possible reflection, while only the other
latent rank is coarsened by ordinal discretization. Therefore, one side
of the latent rank representation remains observable at the individual
level.

When both observed variables are ordinal, neither latent PIT rank is
available at the individual level. Each observed pair identifies only a
rectangular region in the latent rank space, rather than a point on one
axis and an interval on the other. Consequently, the two directional
scores simultaneously contain information losses from both
discretization mappings. In contrast,
Eqs.~\eqref{eq:decomposition_21}--\eqref{eq:decomposition_12} and the
current interval corrections characterize only one-sided
discretization.

When both continuity scores are below $\delta$,
Algorithm~\ref{alg:proposed_method} may still assign the relatively more
continuous variable as $\mathrm{Cont}$ and return a directional result.
Such an output should be interpreted as a heuristic result rather than a
theoretically guaranteed estimate. The current work does not claim
identifiability or consistency for the ordinal--ordinal setting.
Extending \textsc{CALM} to this regime would require two-sided latent-rank
surrogates and joint error bounds for the information losses induced by
both ordinal mappings.

\section{Computational Complexity}
\label{app:computational_complexity}

Let $n$ denote the sample size, $k$ the number of ordinal categories,
and $B$ the number of equal-frequency bins used in the
continuous--ordinal branch. We analyze the computational requirements of
each component separately.

\subsection{Modality determination}

Computing the empirical frequencies and entropy-based continuity score
for each variable requires $\mathcal{O}(n)$ expected time when a hash
table is used to count distinct values, and at most
$\mathcal{O}(n\log n)$ time when the values are sorted. The associated
memory requirement is $\mathcal{O}(m_1+m_2)$, where $m_s$ is the number
of distinct values of $X_s$. Since $m_s\le n$, the worst-case memory
requirement is $\mathcal{O}(n)$.

\subsection{Continuous--ordinal branch}

The continuous--ordinal procedure consists of the following operations.
%
Sorting the continuous observations to compute normalized empirical
ranks requires
$
    \mathcal{O}(n\log n)
$
time and $\mathcal{O}(n)$ memory.
%
Computing the category counts and probabilities requires
$\mathcal{O}(n+k)$ time. Constructing the cumulative probability
boundaries and category-level rank surrogates requires
$\mathcal{O}(k)$ time and memory.
%
The category-wise means of the continuous ranks can be accumulated in
one pass through the data. Hence,
$\widehat D_{X_2\rightarrow X_1}$ requires
    $\mathcal{O}(n+k)$
time and $\mathcal{O}(k)$ auxiliary memory.
%
Once the observations have been sorted for empirical ranking, forming
$B$ equal-frequency bins and accumulating the corresponding surrogate
means requires
    $\mathcal{O}(n+B)$
time and $\mathcal{O}(B)$ auxiliary memory. No additional sorting step is
required because the rank ordering is already available.
%
Computing correction terms
$    \sum_{j=0}^{k-1}\widehat p_j^3$
and the forward and reverse corrections requires
$\mathcal{O}(k)$ time and $\mathcal{O}(1)$ additional memory beyond the
stored category probabilities.

Combining these steps, the time complexity of the continuous--ordinal
branch is
\begin{align}
    T_{\mathrm{C\text{-}O}}(n,k,B)
    &=
    \mathcal{O}\!\left(
        n\log n+n+k+B
    \right) \nonumber\\
    &=
    \mathcal{O}\!\left(
        n\log n+k+B
    \right).
    \label{eq:complexity_continuous_ordinal_time}
\end{align}
Its memory complexity is
\begin{equation}
    S_{\mathrm{C\text{-}O}}(n,k,B)
    =
    \mathcal{O}(n+k+B).
    \label{eq:complexity_continuous_ordinal_memory}
\end{equation}
Since both $k$ and $B$ are no larger than $n$ in the considered setting,
these expressions simplify to
\[
    T_{\mathrm{C\text{-}O}}(n)
    =
    \mathcal{O}(n\log n),
    \qquad
    S_{\mathrm{C\text{-}O}}(n)
    =
    \mathcal{O}(n).
\]

\subsection{Continuous--continuous Branch}

For two continuous variables, computing the normalized empirical ranks
requires
\[
    \mathcal{O}(n\log n)
\]
time and $\mathcal{O}(n)$ memory. The remaining computational cost
depends on the nonparametric rank-regression estimator used to estimate
the two conditional mean functions.

Let $T_{\mathrm{reg}}(n)$ and $S_{\mathrm{reg}}(n)$ denote,
respectively, the time and memory complexities of fitting and evaluating
one directional rank-regression model. Since the regression is performed
in both directions, the continuous--continuous branch has complexity
\begin{equation}
    T_{\mathrm{C-C}}(n)
    =
    \mathcal{O}
    \left(
        n\log n + T_{\mathrm{reg}}(n)
    \right),
    \label{eq:cc_general_time_complexity}
\end{equation}
and
\begin{equation}
    S_{\mathrm{C-C}}(n)
    =
    \mathcal{O}
    \left(
        n + S_{\mathrm{reg}}(n)
    \right).
    \label{eq:cc_general_memory_complexity}
\end{equation}
The constant factor associated with fitting the two directions is omitted
in the asymptotic notation.

For example, under direct kernel or local-polynomial evaluation at all
$n$ observed rank values, each query point may require comparisons with
all $n$ observations. In this case,
\[
    T_{\mathrm{reg}}(n)
    =
    \mathcal{O}(n^2),
\]
and the resulting continuous--continuous branch requires
$\mathcal{O}(n^2)$ time. If the local weights are generated and discarded
sequentially, its working memory remains $\mathcal{O}(n)$.

In the real-world experiments, we use a penalized low-rank B-spline
implementation. Let $d$ denote the number of spline basis functions and
let $L$ denote the number of candidate smoothing parameters. Constructing
the spline design matrix requires $\mathcal{O}(nd)$ time. For each
candidate smoothing parameter, forming the penalized system and computing
the fitted values and leverage values require
\[
    \mathcal{O}(nd^2+d^3)
\]
time. Therefore, the two-direction spline implementation has time
complexity
\begin{equation}
    T_{\mathrm{C-C}}^{\mathrm{spline}}(n,d,L)
    =
    \mathcal{O}
    \left(
        n\log n
        +
        L(nd^2+d^3)
    \right),
    \label{eq:cc_spline_time_complexity}
\end{equation}
and memory complexity
\begin{equation}
    S_{\mathrm{C-C}}^{\mathrm{spline}}(n,d)
    =
    \mathcal{O}(nd+d^2).
    \label{eq:cc_spline_memory_complexity}
\end{equation}

In our implementation, the number of basis functions is bounded by ten
and the smoothing-parameter grid contains 25 values. Hence, $d$ and $L$
are fixed implementation constants, and Eqs.~
\eqref{eq:cc_spline_time_complexity} and
\eqref{eq:cc_spline_memory_complexity} simplify to
\[
    T_{\mathrm{C-C}}^{\mathrm{spline}}(n)
    =
    \mathcal{O}(n\log n),
    \qquad
    S_{\mathrm{C-C}}^{\mathrm{spline}}(n)
    =
    \mathcal{O}(n).
\]

\subsection{Overall complexity}

The automatic modality-determination step requires at most
$\mathcal{O}(n\log n)$ time and therefore does not alter the dominant
complexity of either estimation branch. Because the
continuous--continuous estimation in Algorithm~\ref{alg:proposed_method}
is formulated using a general nonparametric rank-regression procedure,
the overall complexity depends on the selected regression estimator.

Let $T_{\mathrm{reg}}(n)$ and $S_{\mathrm{reg}}(n)$ again denote the time
and memory costs of the continuous--continuous regression procedure. The
overall scalar \textsc{CALM} complexity is
\begin{equation}
    T_{\textsc{CALM}}(n,k,B)
    =
    \mathcal{O}
    \left(
        \max
        \left\{
            n\log n+k+B,\,
            n\log n+T_{\mathrm{reg}}(n)
        \right\}
    \right),
    \label{eq:calm_general_time_complexity}
\end{equation}
and
\begin{equation}
    S_{\textsc{CALM}}(n,k,B)
    =
    \mathcal{O}
    \left(
        \max
        \left\{
            n+k+B,\,
            n+S_{\mathrm{reg}}(n)
        \right\}
    \right).
    \label{eq:calm_general_memory_complexity}
\end{equation}

Under direct kernel or local-polynomial regression,
$T_{\mathrm{reg}}(n)=\mathcal{O}(n^2)$, yielding the worst-case
complexity
\[
    T_{\textsc{CALM}}(n)
    =
    \mathcal{O}(n^2),
    \qquad
    S_{\textsc{CALM}}(n)
    =
    \mathcal{O}(n)
\]
when regression weights are generated on the fly.

For the fixed low-rank B-spline implementation used in the real-world
experiments, $d$ and $L$ are bounded constants. The corresponding scalar
implementation therefore requires
\[
    T_{\textsc{CALM}}^{\mathrm{spline}}(n)
    =
    \mathcal{O}(n\log n),
    \qquad
    S_{\textsc{CALM}}^{\mathrm{spline}}(n)
    =
    \mathcal{O}(n).
\]

When the input is known in advance to be continuous--ordinal, only the
$\mathcal{O}(n\log n)$ continuous--ordinal branch is required. This
explains the low empirical runtime reported in
Table~\ref{tab:runtime_comparison}.

\section{Experimental Results}
\label{app:experimental_results}

\subsection{Synthetic experiments}
\label{app:synthetic_experiments}

\paragraph{Data-generating process.}
We generate bivariate mixed observations from latent continuous
additive-noise models. For each repetition, the latent cause is sampled
from
\[
    Z_{\mathrm{c}}
    \sim
    \mathcal{N}(0,1),
\]
and the latent effect is generated according to
\begin{equation}
    Z_{\mathrm{e}}
    =
    \widetilde f(Z_{\mathrm{c}})
    +
    \sigma\varepsilon,
    \label{eq:appendix_synthetic_anm}
\end{equation}
where $\widetilde f$ denotes the centered and standardized output of the
structural function $f$, $\varepsilon$ is independent effect noise with
zero mean and unit variance, and the noise scale is fixed at
$\sigma=0.5$.

We consider the following four non-injective structural functions:
\begin{align}
    f_{\mathrm{quadratic}}(z)
    &=
    z^2-1,
    \nonumber\\
    f_{\mathrm{cubic}}(z)
    &=
    z^3-z,
    \nonumber\\
    f_{\mathrm{quartic}}(z)
    &=
    z^4-2z^2+z-1,
    \nonumber\\
    f_{\mathrm{sine}}(z)
    &=
    \sin(2z).
    \label{eq:appendix_structural_functions}
\end{align}
The output of each structural function is centered and standardized
before the effect noise is added, ensuring that the signal and noise
scales remain comparable across different mechanisms.

Four effect-noise distributions are considered:
\[
    \mathcal{N}(0,1),
    \qquad
    \operatorname{Laplace}
    \left(
        0,\frac{1}{\sqrt{2}}
    \right),
    \qquad
    \operatorname{Exp}(1)-1,
    \qquad
    \operatorname{Unif}
    \left(
        -\sqrt{3},\sqrt{3}
    \right).
\]
All four noise distributions have zero mean and unit variance before
being multiplied by $\sigma$.

For the observed direction $X\rightarrow Y$, we set
\[
    X=Z_{\mathrm{c}},
    \qquad
    Z_Y=Z_{\mathrm{e}},
\]
where $Z_Y$ is subsequently discretized to obtain the ordinal variable
$Y$. For the reverse direction $Y\rightarrow X$, we set
\[
    X=Z_{\mathrm{e}},
    \qquad
    Z_Y=Z_{\mathrm{c}}.
\]
Thus, the first observed variable remains continuous and the second
observed variable remains ordinal in both causal directions.

\paragraph{Random imbalanced discretization.}
The latent continuous variable $Z_Y$ is discretized into
\[
    Y\in\{0,\ldots,k-1\}.
\]
To avoid imposing exactly equal category frequencies, we first generate
unnormalized category weights
\[
    w_j
    \sim
    \operatorname{Unif}(0.8,1.2),
    \qquad
    j=0,\ldots,k-1,
\]
and normalize them as
\[
    p_j
    =
    \frac{w_j}
    {\sum_{\ell=0}^{k-1}w_\ell}.
\]
The cumulative probabilities
\[
    \sum_{\ell=0}^{j}p_\ell
\]
are then used as sample-quantile locations to construct the ordinal
thresholds. Consequently, the category frequencies are mildly
imbalanced around $1/k$ rather than being exactly equal. All $k$
categories are required to occur in each generated dataset.

In the category-number experiment, different values of $k$ under the
same sample size, structural function, noise distribution, causal
direction, and repetition share the same latent continuous sample.
Only the discretization thresholds and ordinal labels are changed.
This design isolates the effect of discretization granularity from
random variation in the underlying causal data.

\paragraph{Controlled experimental settings.}
We first describe the sample-size and category-number studies. In the sample-size
study, we vary
\[
    n
    \in
    \{50,100,500,1000,5000,10000\}
\]
and repeat the study separately for each fixed number of ordinal
categories
\[
    k\in\{2,4,6\}.
\]
This experiment evaluates the influence of sample size under different
levels of ordinal discretization.

In the category-number study, we vary
\[
    k
    \in
    \{2,4,6,8,10\}
\]
while fixing the sample size at
\[
    n=1000.
\]
Therefore, the three settings
\[
    (n,k)\in
    \{(1000,2),(1000,4),(1000,6)\}
\]
are common to both studies and are included in both the sample-size and
category-number summaries.

Each experimental condition is repeated 100 times for both causal
directions and all four effect-noise distributions. Rather than
generating a separate dataset for every structural function within each
repetition, one function is assigned to each repetition using a balanced
randomized schedule. For each fixed combination of sample size, number
of categories, noise distribution, and true causal direction, the four
structural functions are randomly ordered and each function is used
exactly 25 times. This procedure prevents the aggregate results from
being dominated by any particular causal mechanism.
For the noise-scale study, we fix $n=1000$ and $k=6$
and vary $\sigma\in\{0.1,0.3,0.5,0.7,0.9\}$, pooling
800 runs across both causal directions and four effect-noise
distributions for each noise scale.

For the non-injectivity study, we fix $n=1000$, $k=6$,
and $\sigma=0.5$, with a Gaussian cause and independent
Laplace effect noise. Each setting pools 200 runs across
both causal directions.

\paragraph{Compared methods.}
We compare \textsc{CALM} with DRCD~\cite{maeda2025density},
LiM~\cite{zeng2022causal}, MIC~\cite{wei2018mixed},
MANMs~\cite{yao2025causal}, CAMME~\cite{zhang2018causal},
IGCI~\cite{janzing2012information}, and
bQCD~\cite{tagasovska2020distinguishing} in the
synthetic experiments. Every method receives exactly the same two
observed variables, a continuous variable $X$ and an ordinal variable
$Y$ encoded as $0,\ldots,k-1$. CAMME is reimplemented in our experimental
framework, whereas the implementations of DRCD, LiM, MIC, and MANMs
follow the publicly available comparison framework of
\citet{maeda2025density}.

Since IGCI and bQCD were originally designed for continuous variables,
we adapt both methods to mixed observations by resolving ties within
each ordinal category while preserving the ordering between categories.
For IGCI, observations within each category are randomly assigned
distinct, equally spaced values within a non-overlapping interval
centered at the category label. We employ the integral-based estimator
with a Gaussian reference measure. For bQCD, observations within each
category are randomly assigned distinct empirical rank positions,
followed by a standard normal score transformation of both variables.
The integrated quantile scores are computed using seven-point
Gauss--Legendre quadrature and local empirical quantile regression.
Both adaptations use a fixed random seed and require no access to
the underlying latent variables.

The employed MIC implementation uses a binary likelihood and is therefore
evaluated only when $k=2$. Its results for $k>2$ are marked as not
applicable. Since every synthetic dataset contains a causal relation,
a prediction of no causality or no decision is counted as incorrect.

\paragraph{Evaluation protocol.}
For each method and experimental condition, we report the conservative
direction-identification accuracy
\begin{equation}
    \operatorname{Accuracy}_{\mathrm{all}}
    =
    \frac{
        N_{\mathrm{correct}}
    }{
        N_{\mathrm{attempted}}
    },
    \label{eq:appendix_accuracy_all}
\end{equation}
where runtime errors are retained in the denominator and counted as
incorrect. Settings explicitly marked as not applicable are excluded
from the denominator.

The combined-direction accuracy is calculated by pooling the correct and
attempted runs from both true causal directions:
\begin{equation}
    \operatorname{Accuracy}_{\mathrm{combined}}
    =
    \frac{
        N_{\mathrm{correct},X\rightarrow Y}
        +
        N_{\mathrm{correct},Y\rightarrow X}
    }{
        N_{\mathrm{attempted},X\rightarrow Y}
        +
        N_{\mathrm{attempted},Y\rightarrow X}
    }.
    \label{eq:appendix_combined_accuracy}
\end{equation}
This pooled accuracy is used instead of directly averaging the two
direction-specific accuracies.

\begin{table}[htbp]
    \centering
    \caption{Combined causal-direction accuracy (\%) under different
    sample sizes with the number of ordinal categories fixed at $k=2$.
    The best and second-best results in each row are shown in bold
    and underlined, respectively.}
    \label{tab:k2_sample_size_accuracy}
    \setlength{\tabcolsep}{4pt}
    \renewcommand{\arraystretch}{1.05}
    \begin{tabular}{c|cccccccc}
        \toprule
        Sample size $n$ & \textsc{CALM} & CAMME & MANMs & LiM & DRCD & MIC & IGCI & bQCD \\
        \midrule
        50 & \textbf{69.62} & \underline{65.38} & 41.50 & 34.75 & 20.25 & 10.00 & 50.50 & 61.25 \\
        100 & \textbf{74.88} & 68.75 & 44.88 & 38.62 & 21.75 & 9.12 & 50.25 & \underline{69.25} \\
        500 & \textbf{87.38} & 68.88 & 58.75 & 35.25 & 19.50 & 3.88 & 50.00 & \underline{74.38} \\
        1000 & \textbf{90.50} & 70.38 & 60.62 & 38.12 & 16.75 & 2.38 & 50.00 & \underline{73.38} \\
        5000 & \textbf{87.75} & 70.38 & 58.75 & 43.62 & 17.25 & 0.50 & 50.00 & \underline{74.00} \\
        10000 & \textbf{86.38} & 71.50 & 56.38 & 43.00 & 17.00 & 0.00 & 50.00 & \underline{75.38} \\
        \midrule
        Average & \textbf{82.75} & 69.21 & 53.48 & 38.90 & 18.75 & 4.31 & 50.12 & \underline{71.27} \\
        \bottomrule
    \end{tabular}
\end{table}

\paragraph{Sample-size results under $k=2$.}
Table~\ref{tab:k2_sample_size_accuracy} reports the combined-direction
accuracy when the ordinal variable contains only two categories. Each
entry pools 100 repetitions for each combination of two causal directions
and four effect-noise distributions, yielding 800 attempted runs per
method and sample size. Each of the four structural functions is used
in 25 of the 100 repetitions.
\paragraph{Analysis of the $k=2$ results.}
Under binary discretization, \textsc{CALM} achieves the highest accuracy
at all six sample sizes. Its accuracy increases from 69.62\% at $n=50$
to a peak of 90.50\% at $n=1000$, then decreases to 87.75\% at $n=5000$
and 86.38\% at $n=10000$.

CAMME ranks second at $n=50$, while bQCD ranks second at all five
larger sample sizes. Across the six sample sizes, \textsc{CALM}
achieves an average accuracy of 82.75\%, exceeding that of bQCD
(71.27\%) by 11.48 percentage points. CAMME and MANMs achieve average
accuracies of 69.21\% and 53.48\%, respectively. IGCI remains close to
50\%, while LiM, DRCD, and MIC remain below 50\% at every sample size.

\paragraph{Sample-size results under $k=4$.}
Table~\ref{tab:k4_sample_size_accuracy} reports the combined-direction
accuracy when the ordinal variable contains four categories. As in the
binary setting, each applicable entry pools 800 attempted runs across
both causal directions and all four effect-noise distributions. MIC is
marked as N/A because its implementation assumes a binary outcome.

\begin{table}[htbp]
    \centering
    \caption{Combined causal-direction accuracy (\%) under different
    sample sizes with the number of ordinal categories fixed at $k=4$.
    The best and second-best results in each row are shown in bold
    and underlined, respectively.}
    \label{tab:k4_sample_size_accuracy}
    \setlength{\tabcolsep}{4pt}
    \renewcommand{\arraystretch}{1.05}
    \begin{tabular}{c|cccccccc}
        \toprule
        Sample size $n$ & \textsc{CALM} & CAMME & MANMs & LiM & DRCD & MIC & IGCI & bQCD \\
        \midrule
        50 & \underline{70.38} & 68.88 & 39.38 & 33.12 & 23.50 & N/A & 52.12 & \textbf{72.62} \\
        100 & \underline{77.50} & 71.25 & 41.12 & 32.38 & 27.12 & N/A & 51.62 & \textbf{85.12} \\
        500 & \textbf{90.00} & 73.38 & 53.00 & 27.12 & 26.38 & N/A & 50.62 & \underline{81.38} \\
        1000 & \textbf{96.88} & 73.38 & 52.00 & 24.38 & 25.50 & N/A & 50.12 & \underline{80.12} \\
        5000 & \textbf{95.62} & 75.50 & 50.00 & 27.25 & 25.88 & N/A & 50.25 & \underline{82.62} \\
        10000 & \textbf{95.00} & 76.12 & 50.00 & 26.50 & 21.75 & N/A & 50.00 & \underline{82.50} \\
        \midrule
        Average & \textbf{87.56} & 73.08 & 47.58 & 28.46 & 25.02 & N/A & 50.79 & \underline{80.73} \\
        \bottomrule
    \end{tabular}
\end{table}

\paragraph{Analysis of the $k=4$ results.}
Under four-category discretization, bQCD achieves the highest accuracy
at the two smallest sample sizes, reaching 72.62\% at $n=50$ and
85.12\% at $n=100$. \textsc{CALM} ranks first from $n=500$ onward.
Its accuracy rises from 90.00\% at $n=500$ to 96.88\% at $n=1000$,
then decreases slightly to 95.62\% at $n=5000$ and 95.00\% at $n=10000$.

Across all six sample sizes, \textsc{CALM} achieves an average accuracy
of 87.56\%, exceeding that of bQCD (80.73\%) by 6.83 percentage points.
CAMME ranks third with an average accuracy of 73.08\%. IGCI and MANMs
average 50.79\% and 47.58\%, respectively, while LiM and DRCD both
average below 30\%. At every sample size, \textsc{CALM} achieves higher accuracy with four
categories than with two. The average gain across the six sample sizes
is 4.81 percentage points.

The slight decline in accuracy beyond $n=1000$ for $k=2$ and $k=4$
can be attributed in part to the difference in estimation granularity
between the two directions. As $n$ increases, the number of bins
$B_n=\lfloor n^{1/3}\rfloor$ for $X\rightarrow Y$ increases, whereas
the number of categories for $Y\rightarrow X$ remains fixed, leading to incorrect directional
ordering when $Y$ is the cause. Moreover, with fewer categories,
greater discretization uncertainty may make the sufficient condition
for consistency in Theorem~\ref{thm:Causal Consistency of Corrected_Scores}
harder to satisfy. As shown in Figure~\ref{fig:sensitivity}(a),
this decline is no longer observed when $k=6$.

\paragraph{Effects of category number.}
Figure~\ref{fig:MSE_real_combined_results}(a) reports the mean squared errors between the observable
directional scores and their corresponding latent directional dependence
measures as the number of ordinal categories $k$ increases. When the
latent rank variable $V$ is observed only through an ordinal variable,
each category reveals only that $V$ lies within a probability interval
$[q_j,q_{j+1})$. Replacing the unobserved individual rank by the
category-level surrogate
\[
    \widetilde V
    =
    \mathbb{E}[V\mid X_2]
\]
therefore introduces within-category information loss. More precisely,
the resulting latent-rank approximation error satisfies
\[
    \mathbb{E}
    \left[
        (V-\widetilde V)^2
    \right]
    =
    \frac{1}{12}
    \sum_{j=0}^{k-1}p_j^3,
\]
where $p_j$ denotes the probability of the $j$-th ordinal category.

As $k$ increases, the ordinal partition becomes finer and the maximum
category probability decreases. Consequently, the probability intervals
associated with individual categories become narrower, reducing the
uncertainty about the latent rank within each category. This improves
the approximation of both observable directional components. In the
continuous-to-ordinal direction, the conditional regression based on
$\widetilde V$ approaches that based on the latent rank $V$. In the
ordinal-to-continuous direction, the category-wise conditional means
provide an increasingly refined approximation to the reverse latent
regression function.

The decreasing MSEs in Figure~\ref{fig:MSE_real_combined_results}(a) therefore indicate that the observable
directional scores become progressively closer to their latent
counterparts as the ordinal resolution increases. This trend is
consistent with Corollary~\ref{cor:mixed_asymptotic}, which establishes
that, when the maximum category probability converges to zero, the two
observable directional scores converge to their corresponding latent
directional dependence measures. The remaining errors at finite $k$ can
be attributed to residual within-category rank uncertainty, finite-sample
estimation of category probabilities and conditional means, and the
approximation error introduced by the histogram-regression procedure.

\paragraph{Ablation of the correction terms.}
To examine whether the corrections are most useful when $k$ is
small, we evaluate four variants of \textsc{CALM} on the same
datasets. In Eq.~\eqref{eq:corrected_directional_estimates}, we
retain neither correction, only $\widehat\Delta_{X\to Y}$, only
$\widehat\Delta_{Y\to X}$, or both corrections. We fix $n=1000$
and $\sigma=0.5$ and vary $k\in\{2,4,6\}$. Each entry in
Table~\ref{tab:calm_correction_ablation} pools 800 runs across
both causal directions and the four effect-noise distributions,
with the four structural functions equally represented.

\begin{table}[htbp]
    \centering
    \caption{Combined causal-direction accuracy (\%) of the four
    correction variants. The best and second-best results in each
    row are shown in bold and underlined, respectively.}
    \label{tab:calm_correction_ablation}
    \setlength{\tabcolsep}{6pt}
    \renewcommand{\arraystretch}{1.05}
    \begin{tabular}{c|cccc}
        \toprule
        $k$ & No correction & $\widehat\Delta_{X\to Y}$ only
        & $\widehat\Delta_{Y\to X}$ only & Both corrections \\
        \midrule
        2 & 68.12 & 50.00 & \underline{73.25} & \textbf{90.50} \\
        4 & \underline{89.62} & 75.12 & 86.25 & \textbf{96.88} \\
        6 & \underline{97.38} & 91.88 & 95.50 & \textbf{98.75} \\
        \bottomrule
    \end{tabular}
\end{table}
\paragraph{Analysis of the ablation results.}
Table~\ref{tab:calm_correction_ablation} demonstrates the effectiveness
of the proposed correction terms. Applying both corrections consistently
achieves the highest accuracy across all evaluated values of $k$,
outperforming the uncorrected variant by 22.38, 7.25, and 1.38
percentage points at $k=2$, $4$, and $6$, respectively.
The improvement is particularly pronounced under binary discretization,
where the accuracy increases from 68.12\% to 90.50\%.

Moreover, applying either correction individually does not consistently
improve the identification accuracy, whereas their joint application
outperforms both single-correction variants across all settings.
These results highlight the complementary roles of the two correction
terms in mitigating discretization-induced information loss.
The diminishing improvement as $k$ increases is also consistent with
the theoretical analysis that finer ordinal discretization reduces
the approximation error of the observable directional scores.

\paragraph{Linear structural mechanism.}
To examine the role of non-injectivity, we replace the four
non-injective functions in the synthetic experiments with the
identity function $f(z)=z$. We retain the signal standardization
in Eq.~\eqref{eq:appendix_synthetic_anm} and fix $\sigma=0.5$.
The distribution pairs for the latent cause and the independent
effect noise are Gaussian--Gaussian, Gaussian--Laplace, and
Laplace--Laplace, with the cause listed first. All distributions
have zero mean and unit variance before noise scaling. We vary $n$ at
$k=6$ and vary $k$ at $n=1000$. Each applicable entry in
Table~\ref{tab:calm_linear_mechanism} pools 600 attempted runs
over the three distribution pairs, both directions, and
100 repetitions per combination.

\begin{table}[htbp]
    \centering
    \caption{Combined causal-direction accuracy (\%) under the
    linear mechanism. The shared setting $(n,k)=(1000,6)$ is
    reported once. Bold and underlined values denote the highest
    and second-highest distinct accuracies in each row, respectively.
    MIC is applicable only at $k=2$.}
    \label{tab:calm_linear_mechanism}
    \setlength{\tabcolsep}{4pt}
    \renewcommand{\arraystretch}{1.05}
    \begin{tabular}{cc|cccccccc}
        \toprule
        $n$ & $k$ & \textsc{CALM} & CAMME & MANMs & LiM & DRCD & MIC & IGCI & bQCD \\
        \midrule
        50 & 6 & \underline{50.00} & 42.67 & 49.33 & 47.83 & 37.50 & N/A & \textbf{50.17} & 41.17 \\
        100 & 6 & \textbf{50.00} & 37.33 & \underline{49.33} & 47.00 & 45.83 & N/A & \textbf{50.00} & 45.83 \\
        500 & 6 & 50.00 & 36.00 & 47.33 & 49.17 & \textbf{52.50} & N/A & 50.00 & \underline{50.50} \\
        1000 & 6 & 50.00 & 33.33 & \underline{50.17} & 48.83 & \textbf{53.33} & N/A & 50.00 & 50.00 \\
        5000 & 6 & \underline{50.00} & 31.67 & \underline{50.00} & 48.50 & \textbf{51.50} & N/A & \underline{50.00} & \underline{50.00} \\
        10000 & 6 & \underline{50.00} & 29.50 & \underline{50.00} & 49.67 & \textbf{53.83} & N/A & \underline{50.00} & \underline{50.00} \\
        \midrule
        1000 & 2 & 50.00 & 49.83 & 50.33 & \underline{50.67} & \textbf{52.83} & 50.00 & 50.00 & 50.00 \\
        1000 & 4 & \underline{50.00} & 44.50 & \underline{50.00} & 44.00 & \textbf{53.67} & N/A & \underline{50.00} & \underline{50.00} \\
        1000 & 8 & 50.00 & 24.33 & 49.83 & 48.17 & \textbf{52.50} & N/A & 50.00 & \underline{50.83} \\
        1000 & 10 & \underline{50.00} & 19.17 & \underline{50.00} & 47.00 & \textbf{53.00} & N/A & \underline{50.00} & \textbf{53.00} \\
        \bottomrule
    \end{tabular}
\end{table}

\paragraph{Analysis of the linear mechanism results.}
As shown in Table~\ref{tab:calm_linear_mechanism}, all evaluated
methods exhibit limited performance under the linear mechanism,
with most accuracies close to or below the chance level of 50\%.
The highest accuracy across all methods and settings is only
53.83\%. \textsc{CALM} achieves 50.00\% accuracy across all
evaluated sample sizes and category numbers.

The linear mechanism violates the non-injectivity assumption
(Assumption~\ref{ass:2}), which is central to our theoretical
establishment of latent directional asymmetry. Interestingly,
as shown in Figure~\ref{fig:sensitivity}(d), \textsc{CALM}
achieves 98.00\% accuracy even when the effective non-injectivity
degree is zero, corresponding to the injective cubic mechanism
$f_0(z)=z^3$. Taken together, these results indicate that
\textsc{CALM} may still successfully identify causal directions
under certain injective mechanisms, although its performance
depends on the underlying causal mechanism and is no longer
theoretically guaranteed when Assumption~\ref{ass:2} is violated.

\paragraph{Discretization masking of non-injectivity.}
We next examine whether the placement of ordinal thresholds can
obscure the non-injective structure of the latent mechanism.
We use the standardized cubic function
$g(z)=(z^3-z)/\sqrt{10}$ with $Z_{\mathrm{c}}\sim\mathcal N(0,1)$
and $Z_{\mathrm{e}}=g(Z_{\mathrm{c}})+\sigma\varepsilon$.
We fix $n=1000$ and report the results at $\sigma=0.5$ for
$k\in\{2,3,4,6\}$.

Let $a=1/\sqrt{3}$ and $b=2a^3/\sqrt{10}$. The noiseless
mechanism has turning points at $\pm a$, with $g(-a)=b$ and
$g(a)=-b$. When the effect is discretized ($X\to Y$), we
consider the interval $[-b,b]$ between these two output values.
When the cause is discretized ($Y\to X$), we consider its
preimage $g^{-1}([-b,b])=[-2a,2a]$.

For each latent sample, we compare three threshold schemes.
Under \emph{full masking}, all thresholds lie outside the relevant
interval, so the entire interval falls within one category.
Under \emph{partial masking}, the $k-1$ thresholds divide the
interval into $k$ equal segments. Under \emph{random discretization},
we draw independent weights $w_j\sim\operatorname{Unif}(0.85,1.15)$
and use the cumulative normalized weights as quantile levels,
without constraining the thresholds relative to the interval.
For the fully masked and random schemes, we estimate quantiles
from an independent reference sample of 200,000 observations.
Each entry in Table~\ref{tab:calm_discretization_masking} pools
400 directional decisions from 100 repetitions per combination of
causal direction and effect-noise distribution (Gaussian or Laplace).

\begin{table}[htbp]
    \centering
    \caption{Combined causal-direction accuracy (\%) of \textsc{CALM}
    under three threshold schemes at $n=1000$ and $\sigma=0.5$.
    The highest accuracy in each row is shown in bold.}
    \label{tab:calm_discretization_masking}
    \setlength{\tabcolsep}{7pt}
    \renewcommand{\arraystretch}{1.05}
    \begin{tabular}{c|ccc}
        \toprule
        $k$ & Fully masked & Partially masked & Random \\
        \midrule
        2 & 50.00 & \textbf{89.50} & 88.00 \\
        3 & 50.00 & 96.00 & \textbf{96.50} \\
        4 & 50.00 & 99.75 & \textbf{100.00} \\
        6 & 50.00 & \textbf{100.00} & \textbf{100.00} \\
        \bottomrule
    \end{tabular}
\end{table}

\paragraph{Analysis of the masking results.}
As shown in Table~\ref{tab:calm_discretization_masking},
\textsc{CALM} achieves only 50.00\% accuracy under full masking,
regardless of the number of ordinal categories. In contrast,
even under binary discretization ($k=2$), introducing a single
threshold within the folding interval substantially improves
the accuracy to 89.50\%. Under partial masking, the accuracy
further increases to 96.00\% at $k=3$ and reaches 100\% at $k=6$.
Similar performance is observed under random discretization.

These results suggest that \textsc{CALM} can achieve high
identification accuracy even when the non-injective structure
is only partially preserved after discretization. In particular,
preserving limited information about the underlying non-injectivity
may already be sufficient for reliable causal-direction
identification in the considered settings.

\subsection{Real-world experiments}
\label{app:real_world_experiments}

\paragraph{Dataset and ground-truth directions.}
We evaluate the compared methods on the Cause-Effect Pairs benchmark
provided by the Max Planck Institute for Intelligent Systems in
T\"ubingen \cite{Mooij2016DistinguishingCF}. The benchmark contains 108
real-world observational cause--effect pairs with annotated causal
directions and is widely used for evaluating causal-direction
identification without temporal information. The pairs originate from
heterogeneous physical, biological, meteorological, and socioeconomic
domains. For example, one physiological pair records walking speed as
the cause and heart rate as the effect
\cite{mackay2003information}. The benchmark is publicly available on
Zenodo at
\url{https://zenodo.org/records/14861446}.

The official causal direction and benchmark weight of each pair are read
from \texttt{pairmeta.txt}. The two variable groups are ordered according
to their original column positions, and the ground-truth label is defined
as
\[
    1:
    \mathrm{Var}_1\rightarrow\mathrm{Var}_2,
    \qquad
    2:
    \mathrm{Var}_2\rightarrow\mathrm{Var}_1.
\]
An auxiliary ground-truth file, when available, is used only for
consistency checking and never overrides the direction specified in
\texttt{pairmeta.txt}.

\paragraph{Dataset preprocessing.}
Description files are excluded, and only the numerical data file
associated with each benchmark pair is retained. For each dataset, rows
containing missing or non-finite values in the required variables are
removed. A dataset is excluded when its metadata or required columns
cannot be read, fewer than three valid observations remain, or at least
one required variable is constant.

All 108 pairs pass these checks. Of these, 102 contain two scalar
variables and six contain at least one multidimensional variable
group. We apply the continuity rule below to the 102 scalar pairs
and evaluate the six remaining pairs using the group-level
extension described below.

\paragraph{Continuity-based data-type determination.}
For each scalar variable $X_s$, we compute the relative continuity score
\[
    \widehat C(X_s)
    =
    \frac{\widehat H(X_s)}{\log n},
\]
where
\[
    \widehat H(X_s)
    =
    -\sum_{r=1}^{m_s}
    \widehat p_{sr}\log\widehat p_{sr}.
\]
Here, $m_s$ denotes the number of distinct observed values and
$\widehat p_{sr}$ is the empirical probability of the $r$-th distinct
value.

A scalar pair is assigned to the continuous--continuous branch when
\[
    \min
    \left\{
        \widehat C(X_1),
        \widehat C(X_2)
    \right\}
    >
    \delta.
\]
Otherwise, the variable with the larger continuity score is treated as
the relatively continuous variable, whereas the other variable is
treated as ordinal or discrete. If the two continuity scores are equal
up to numerical tolerance, the first variable is assigned as the
continuous side. We evaluate
\[
    \delta
    \in
    \{0.4,0.5,0.6,0.7,0.8\}.
\]
We refer to the two scalar estimation branches as continuous--continuous
(C--C) and continuous--ordinal (C--O). These labels describe the
assignment made by the continuity rule. Pairs with both scores at
most $\delta$ also enter the C--O branch, where the variable with the larger score
serves as the continuous input, subject to the tie rule above.

\paragraph{Estimation for scalar continuous--continuous pairs.}
For scalar pairs classified as continuous--continuous, we implement the
nonparametric rank-regression step in
Section~\ref{app:continuous_continuous_estimation} using penalized
low-rank B-splines. Both variables are first transformed into normalized
empirical ranks. Cubic B-splines are used whenever the sample size and
the number of distinct predictor values permit; the spline degree is
automatically reduced for very small or highly tied samples.

The number of basis functions is selected according to the sample size.
We use 4, 6, 8, and 10 basis functions for sample sizes below 30, below
100, below 500, and otherwise, respectively. A second-order difference
penalty is applied whenever possible, with a first-order penalty used
when too few basis functions are available. The smoothing parameter is
selected by generalized cross-validation from 25 logarithmically spaced
candidate values between $10^{-6}$ and $10^{6}$.

To reduce the optimistic bias caused by evaluating a fitted regression
function on the same observations used for estimation, the directional
scores are computed using analytic leave-one-out predictions. Let
\[
    \widehat m_{2\mid1}^{(-i)}
    \left(
        \widehat R_i^{X_1}
    \right)
\]
denote the leave-one-out prediction of $\widehat R_i^{X_2}$ from
$\widehat R_i^{X_1}$. Using the total-variance identity, the forward
directional dependence is estimated by
\begin{equation}
    \widehat\rho_{X_1\rightarrow X_2}^{\,2}
    =
    12
    \left[
        \widehat{\operatorname{Var}}
        \left(
            \widehat R^{X_2}
        \right)
        -
        \frac{1}{n}
        \sum_{i=1}^{n}
        \left\{
            \widehat R_i^{X_2}
            -
            \widehat m_{2\mid1}^{(-i)}
            \left(
                \widehat R_i^{X_1}
            \right)
        \right\}^{2}
    \right]_{+},
    \label{eq:real_cc_forward_score}
\end{equation}
where $[a]_{+}=\max\{a,0\}$.

Likewise, let
\[
    \widehat m_{1\mid2}^{(-i)}
    \left(
        \widehat R_i^{X_2}
    \right)
\]
denote the leave-one-out prediction of $\widehat R_i^{X_1}$ from
$\widehat R_i^{X_2}$. The reverse directional dependence is estimated by
\begin{equation}
    \widehat\rho_{X_2\rightarrow X_1}^{\,2}
    =
    12
    \left[
        \widehat{\operatorname{Var}}
        \left(
            \widehat R^{X_1}
        \right)
        -
        \frac{1}{n}
        \sum_{i=1}^{n}
        \left\{
            \widehat R_i^{X_1}
            -
            \widehat m_{1\mid2}^{(-i)}
            \left(
                \widehat R_i^{X_2}
            \right)
        \right\}^{2}
    \right]_{+}.
    \label{eq:real_cc_reverse_score}
\end{equation}

The same spline construction, smoothing-parameter grid, and
model-selection rule are used in both directions. The direction
associated with the larger score is returned. An exact numerical tie is
recorded as no decision.

The common factor $12$ is omitted internally when the implementation
only compares the ordering of the two scores, because multiplying both
scores by the same positive constant does not change the selected
direction. The factor is retained in Eqs.~
\eqref{eq:real_cc_forward_score} and
\eqref{eq:real_cc_reverse_score} so that the reported quantities remain
on the scale of the directional dependence measure in Definition~2.

\paragraph{Estimation for scalar continuous--ordinal pairs.}
For a scalar pair classified as continuous--ordinal, the variables are
internally reordered so that the relatively continuous variable is
supplied as the first input and the ordinal variable as the second input.
The ordinal side is encoded losslessly according to its observed ordered
values; no additional binary or equal-frequency discretization is
introduced.

We then apply \textsc{COCALM} as described in
Algorithm~\ref{alg:cocalm}. The normalized rank of the continuous
variable and the category-wise latent-rank surrogate of the ordinal
variable are used to estimate
\[
    \widehat D_{\mathrm{Cont}\rightarrow\mathrm{Ord}}
    \quad\text{and}\quad
    \widehat D_{\mathrm{Ord}\rightarrow\mathrm{Cont}}.
\]
After adding the corresponding discretization corrections, the final
scores are
\[
    \widehat\rho_{\mathrm{Cont}\rightarrow\mathrm{Ord}}^{\,2}
    =
    \widehat D_{\mathrm{Cont}\rightarrow\mathrm{Ord}}
    +
    \widehat\Delta_{\mathrm{Cont}\rightarrow\mathrm{Ord}},
\]
and
\[
    \widehat\rho_{\mathrm{Ord}\rightarrow\mathrm{Cont}}^{\,2}
    =
    \widehat D_{\mathrm{Ord}\rightarrow\mathrm{Cont}}
    +
    \widehat\Delta_{\mathrm{Ord}\rightarrow\mathrm{Cont}}.
\]
The larger corrected score determines the estimated direction, which is
subsequently mapped back to the original ordering of the two variables.

\paragraph{Empirical extension to multidimensional pairs.}
The theoretical guarantees developed in this work concern strictly
bivariate scalar observations. To avoid discarding benchmark pairs in
which the cause or effect contains multiple observed dimensions, we
additionally use an implementation-level extension for the real-world
evaluation.

For \textsc{CALM}, every component of the two variable groups is first
transformed into a normalized empirical rank. Let
\[
    \mathbf R_1
    =
    \left(
        R_{1,1},\ldots,R_{1,d_1}
    \right),
    \qquad
    \mathbf R_2
    =
    \left(
        R_{2,1},\ldots,R_{2,d_2}
    \right)
\]
denote the two rank-transformed variable groups.

The group-level conditional mean functions are estimated using five-fold
cross-fitting with Extra-Trees regressors. Each regressor contains 500
trees and uses a minimum leaf size of five. Let
\[
    \widehat{\operatorname{MSE}}_{\mathrm{CF}}
    \left(
        R_{2,\ell}\mid\mathbf R_1
    \right)
\]
denote the mean squared error computed from out-of-fold predictions of
the $\ell$-th component of $\mathbf R_2$. The group-level forward score
is
\begin{equation}
    \widehat\rho_{\mathbf X_1\rightarrow\mathbf X_2}^{\,2}
    =
    \frac{12}{d_2}
    \sum_{\ell=1}^{d_2}
    \left[
        \widehat{\operatorname{Var}}
        \left(
            R_{2,\ell}
        \right)
        -
        \widehat{\operatorname{MSE}}_{\mathrm{CF}}
        \left(
            R_{2,\ell}\mid\mathbf R_1
        \right)
    \right]_{+}.
    \label{eq:real_group_forward_score}
\end{equation}

Analogously, the group-level reverse score is
\begin{equation}
    \widehat\rho_{\mathbf X_2\rightarrow\mathbf X_1}^{\,2}
    =
    \frac{12}{d_1}
    \sum_{\ell=1}^{d_1}
    \left[
        \widehat{\operatorname{Var}}
        \left(
            R_{1,\ell}
        \right)
        -
        \widehat{\operatorname{MSE}}_{\mathrm{CF}}
        \left(
            R_{1,\ell}\mid\mathbf R_2
        \right)
    \right]_{+}.
    \label{eq:real_group_reverse_score}
\end{equation}
The larger group-level score determines the reported direction.

For the baseline methods, all cross-group scalar component pairs are
ranked according to their absolute Spearman dependence. At most 64 of the
strongest component pairs are retained. Each applicable scalar baseline
is then applied to these selected pairs, and the resulting directions
are combined using an absolute-Spearman-weighted vote. For CAMME, only
component pairs classified as containing exactly one continuous variable
and one ordinal or discrete variable contribute to the vote.

This multidimensional treatment is introduced solely as an empirical
benchmark extension. The current theoretical identifiability and
consistency results do not apply directly to multidimensional variable
groups.

\paragraph{Compared methods.}
We compare \textsc{CALM} with DRCD~\cite{maeda2025density},
LiM~\cite{zeng2022causal}, MIC~\cite{wei2018mixed},
MANMs~\cite{yao2025causal}, CAMME~\cite{zhang2018causal},
IGCI~\cite{janzing2012information}, and
bQCD~\cite{tagasovska2020distinguishing}.

For scalar continuous--continuous pairs, LiM, MIC, MANMs, IGCI,
and bQCD use their continuous-input implementations. We apply
DRCD through the relative-granularity adapter. CAMME requires
exactly one variable to exceed the continuity threshold and is
therefore inapplicable to continuous--continuous pairs.

For scalar pairs assigned to the continuous--ordinal branch, we
preserve the observed ordering of the ordinal variable. For IGCI
and bQCD, we average scores over ten randomized continuations
that break ties within categories while preserving the order
between categories. We use the integral estimator with a Gaussian
reference measure for IGCI. Our Python implementation of bQCD uses
local empirical conditional quantiles and seven-point
Gauss--Legendre quadrature.
The MIC implementation used in this branch requires a binary
ordinal variable. For multidimensional pairs, we use the
component-wise voting procedure described above for all baselines.

\paragraph{Evaluation metrics.}
Our primary metric is the strict benchmark-weighted accuracy
\begin{equation}
    \operatorname{Acc}_{\mathrm{weighted}}
    =
    \frac{
        \sum_{i=1}^{N}
        \omega_i
        \mathbb{I}
        \left(
            \widehat G_i=G_i
        \right)
    }{
        \sum_{i=1}^{N}\omega_i
    },
    \label{eq:real_weighted_accuracy}
\end{equation}
where $N$ is the number of pairs, $\omega_i$ is the weight in
\texttt{pairmeta.txt}, $G_i$ is the benchmark direction, and
$\widehat G_i$ is the estimated direction. We use the same
weights for all methods. The weights reduce the contribution
of closely related pairs. All retained pairs enter the evaluation.
An incorrect direction, a failure to return a direction, an
unsupported input type, or a runtime error contributes zero to
the numerator without changing the denominator.

For the breakdown by data type, we restrict both sums in
Eq.~\eqref{eq:real_weighted_accuracy} to the corresponding subset.
We also report unweighted accuracy, obtained by setting all
$\omega_i=1$ within that subset. Overall accuracy is computed
directly over all 108 pairs.

\begin{figure}[tbp]
    \centering 
    \includegraphics[width=10cm]
    {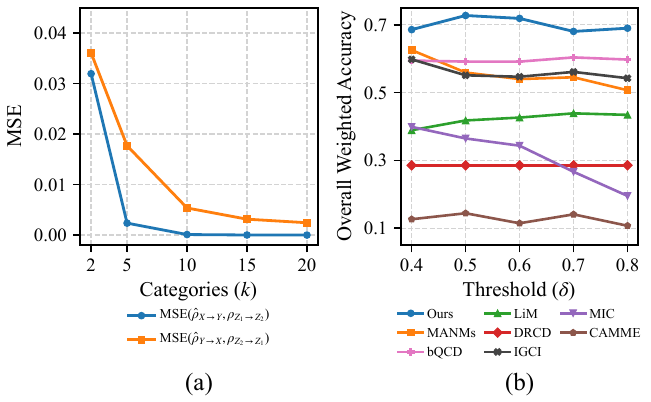}
    \caption{%
    (a) Mean squared errors between the observable directional scores and
    their corresponding latent directional dependence measures under
    different numbers of ordinal categories $k$.
    (b) Strict benchmark-weighted accuracy of the compared methods on the
    Cause-Effect Pairs benchmark under different continuity thresholds
    $\delta$. Incorrect directions, no-direction outputs, unsupported
    data types, and runtime failures are counted as incorrect.}
    \vspace{-5mm}
\label{fig:MSE_real_combined_results}
\end{figure}



\paragraph{Overall results across continuity thresholds.}
Figure~\ref{fig:MSE_real_combined_results}(b) shows that \textsc{CALM} consistently achieves the highest benchmark-weighted accuracy across all five evaluated thresholds, ranging from 68.01\% to 72.71\% and peaking at $\delta=0.5$. Among the baselines, MANMs reaches the highest single-threshold accuracy at $\delta=0.4$ (62.52\%) but degrades as $\delta$ increases, whereas bQCD is the strongest and most stable competitor at $\delta=0.5$ (59.12\%), followed by MANMs (55.90\%) and IGCI (55.09\%).

\paragraph{Results by data type at $\delta=0.5$.}
To further inspect performance across heterogeneous modalities, we fix $\delta=0.5$ for all eight methods and stratify the 108 benchmark pairs into 71 continuous--continuous (C--C) pairs, 31 scalar continuous--ordinal (C--O) pairs, and six multidimensional pairs (Table~\ref{tab:real_by_type}).

\begin{table}[htbp]
    \centering
    \caption{Causal-direction accuracy (\%) at $\delta=0.5$.
    Acc. and WAcc. denote unweighted and benchmark-weighted
    accuracy, respectively. Parentheses give the number of pairs.
    Bold and underlined values denote the highest and second-highest
    distinct accuracies in each column, respectively.}
    \label{tab:real_by_type}
    \setlength{\tabcolsep}{4pt}
    \renewcommand{\arraystretch}{1.05}
    \begin{tabular}{lccccccc}
        \toprule
        & \multicolumn{2}{c}{C--C (71)}
        & \multicolumn{2}{c}{C--O (31)}
        & \multicolumn{1}{c}{Multidim. (6)}
        & \multicolumn{2}{c}{Overall (108)} \\
        \cmidrule(lr){2-3}\cmidrule(lr){4-5}\cmidrule(lr){6-6}\cmidrule(lr){7-8}
        Method & Acc. & WAcc. & Acc. & WAcc. & Acc. & Acc. & WAcc. \\
        \midrule
        \textsc{CALM} & \textbf{69.01} & \underline{66.90} & \textbf{87.10} & \textbf{82.18} & \textbf{66.67} & \textbf{74.07} & \textbf{72.71} \\
        CAMME & 0.00 & 0.00 & 54.84 & 37.26 & 33.33 & 17.59 & 14.42 \\
        MANMs & \underline{66.20} & \textbf{68.08} & 19.35 & 32.36 & \textbf{66.67} & 52.78 & 55.90 \\
        LiM & 43.66 & 40.84 & 38.71 & 44.97 & 16.67 & 40.74 & 41.77 \\
        DRCD & 12.68 & 9.73 & 45.16 & \underline{63.42} & 33.33 & 23.15 & 28.54 \\
        MIC & \underline{66.20} & 53.43 & 3.23 & 7.27 & \underline{50.00} & 47.22 & 36.47 \\
        IGCI & 50.70 & 58.19 & 25.81 & 47.88 & \textbf{66.67} & 44.44 & 55.09 \\
        bQCD & \underline{66.20} & 66.12 & \underline{61.29} & 45.03 & \underline{50.00} & \underline{63.89} & \underline{59.12} \\
        \bottomrule
    \end{tabular}
\end{table}

\textsc{CALM} delivers its most pronounced advantage on our target C--O subset, correctly identifying 27 of the 31 pairs (87.10\% Acc., 82.18\% WAcc.). This outperforms the runner-up bQCD by 25.81 percentage points in unweighted accuracy (61.29\%) and exceeds the strongest weighted baseline DRCD by 18.76 percentage points (63.42\%), while continuous-oriented methods such as MANMs and IGCI degrade sharply on mixed pairs. Crucially, unlike mixed-only baselines whose performance collapses on continuous pairs (e.g., DRCD at 9.73\% WAcc. and CAMME at 0.00\%), \textsc{CALM} also remains top-performing on the C--C subset, achieving the highest unweighted accuracy (49 of 71, or 69.01\%) and a close second in weighted accuracy (66.90\% versus 68.08\% for MANMs).

On the six multidimensional pairs, \textsc{CALM} ties for first place by correctly identifying four directions (66.67\%); since only pair~0105 carries positive benchmark weight in this subset, we report unweighted accuracy here while retaining all benchmark weights for the overall score. Combining all 108 pairs, \textsc{CALM} identifies 80 directions correctly, attaining 74.07\% unweighted accuracy and 72.71\% benchmark-weighted accuracy——surpassing the strongest overall baseline bQCD by 10.18 and 13.59 percentage points, respectively.

Finally, the strict evaluation protocol highlights the practical advantage of \textsc{CALM}'s unified modality-handling design. At $\delta=0.5$, seven of the 31 C--O pairs have both continuity scores at most $\delta$ (leaving 24 eligible for CAMME), CAMME is inapplicable to all 71 C--C pairs, and only three C--O pairs are binary (eligible for MIC). By contrast, \textsc{CALM} handles all 108 heterogeneous pairs seamlessly without sacrificing accuracy on either continuous or mixed-modality regimes.

\end{document}